\pdfoutput=1

\documentclass[jimaging,article,accept,moreauthors]{Definitions/mdpi}

\firstpage{1}
\pubvolume{12}
\issuenum{12}
\articlenumber{622}
\pubyear{2026}
\copyrightyear{2026}
\externaleditor{Hichem Sahbi}
\datereceived{1 October 2026}
\daterevised{26 November 2026}
\dateaccepted{1 December 2026}
\datepublished{5 December 2026}

\Title{A Graphical Framework for Knowledge Exchange Between Humans and Neural Networks}

\Author{Wanrong Zheng %
 $^{1}$\orcidA{}, Yunhao Ge $^{1}$, Xingrui Wang $^{2}$, Di Wu $^{1}$, Zhi Xu $^{3}$, Ziyan Wu $^{4}$ and Laurent Itti $^{1,}$*}

\AuthorNames{Wanrong Zheng, Yunhao Ge, Xingrui Wang, Di Wu, Zhi Xu, Ziyan Wu and Laurent Itti}

\address{%
$^{1}$ \quad Thomas Lord Department of Computer Science, University of Southern California%
, Los Angeles, CA 90089, USA; wanrongz@usc.edu (W.Z.) %
\\
$^{2}$ \quad Department of Computer Science, Johns Hopkins University, Baltimore, MD 21218, USA\\
$^{3}$ \quad Department of Electrical and Computer Engineering, Northeastern University, Boston, MA 02115, USA\\
$^{4}$ \quad United Imaging Intelligence, Boston, MA 02210, USA}

\corres{Correspondence: itti@usc.edu}

\abstract{How could humans better teach, understand, and communicate with artificial neural networks? Currently, network reasoning is mostly opaque. Attempts at modifying it usually involve the costly addition of new labeled data and retraining, with no guarantee that the desired improvement will be achieved. Here, we develop a framework that allows humans to understand the reasoning logic of an image classification network easily and intuitively. Specifically, our proposed Human--Network Interface (HNI) translates the opaque network inference process into a Structural Concept Graph. This representation explicitly models visual concepts and their spatial--structural dependencies, allowing human experts to leverage domain knowledge to directly prune associations they judge to be spurious. We then apply a partial knowledge distillation mechanism to seamlessly transfer the human-corrected reasoning logic back into the original network architecture. Empirical evaluations on standard benchmarks and a compositional zero-shot learning task suggest that HNI allows the refined model to serve as a drop-in replacement, improving classification accuracy on targeted error-prone classes without an observed reduction in accuracy on the remaining classes.}


\begin{document}

\section{Introduction}

The current predominant approach to supervised teaching of neural networks resembles the repetitive act of ``cramming'' for an exam by repeatedly rehearsing content from flash cards (annotated training datasets). This often positions humans as peripheral to neural network learning, emphasizing data collection and model tuning over possibly deeper interactions. This, in~turn, hinders direct and efficient knowledge exchange, making it challenging for humans to convey their knowledge to neural networks and vice versa~\cite{bostrom2018ethics}. As~Socrates famously said, ``I cannot teach anybody anything. I can only make them think'' \cite{babbitt1927plutarch}. This naturally prompts us to explore a new role for humans in teaching neural networks, not only by providing large amounts of annotated data but~also by guiding and refining the network's thought process or reasoning logic. Here, we hence define a new paradigm for improving the efficiency of human--neural network interaction, emphasizing the need for better techniques~\cite{lake2017building} that enable direct teaching and learning. By~bridging the communication gap between humans and neural networks, we can unlock the full potential of this knowledge exchange; while our work remains a highly simplified form of a Socratic conversation or dialogue between humans and networks, it is a significant step beyond the prevailing cramming of annotated~datasets.

As machine learning (ML) systems become ubiquitous in our lives%
~\cite{shen2017deep,davenport2019potential,jumper2021highly,rombach2022high,kuang2025natural}, the~need to understand, explain, and~trust ML systems is ever growing~\cite{zerilli2019algorithmic,vold2024human}. Both humans and neural networks have their respective strengths and can offer valuable insights to one another~\cite{hinton2018deep,daneshvar2024artificial}.
Especially when a network makes mistakes, a~good human teacher may be able to contribute additional prior knowledge and domain expertise, causal inference abilities, and~common sense to~help correct these mistakes. However, the~lack of an effective knowledge exchange interface has made it hard for a human to locate the reason for a network's error, not to mention correct the~error.

There are two main challenges for the interaction between humans and networks: (1)~interpretability~\cite{gilpin2018explaining,nematzadeh2025model} for humans, i.e.,~how to understand the reasoning logic of a network and how to correctly locate the reasons for errors~\cite{ge2021peek}, and (2) changing a network's logic and decision, i.e.,~once humans locate an error of the network, how to correct it and improve the network's performance. Interpreting networks has traditionally been approached through ``feature-based'' explanation methods~\cite{ACE_NIPS2019,fel2023craft} that involve modifying input features (e.g., pixels, super-pixels, and word vectors) by either removing~\cite{ribeiro2016model} or perturbing some of them (through zeroing out, blurring, and shuffling) \cite{sundararajan2017axiomatic,smilkov2017smoothgrad,li2024can} to observe the consequences on a network's output. These methods aim to titrate the importance of each feature in the model's predictions. For~visual interpretation, class-discriminative attention maps can be generated to highlight image regions that strongly support the network's decision~\cite{zhou2016learning,selvaraju2017grad}. However, these approaches have been criticized for reliability issues~\cite{ghorbani2019interpretation,adebayo2018sanity}, vulnerability to adversarial perturbations~\cite{kindermans2019reliability}, and~susceptibility to human confirmation biases~\cite{kim2018interpretability}. Additionally, they do not necessarily improve human understanding of the \mbox{model~\cite{poursabzi2021manipulating,salimzadeh2024dealing}}.
Interacting with neural networks has been a topic of interest in Human-in-the-Loop Machine Learning (HILML) \cite{dellermann2021future,vats2024survey,shen2024towards} and Interactive Machine Learning (IML) \cite{10.5555/514412.514417}. These ML-centered approaches typically involve a pipeline where models are retrained using human-curated data~\cite{dellermann2021future}. In~this process, humans essentially act as ``servers'' around the ML process, by~being involved in data production, ML modeling, and~model evaluation and refinement~\cite{Maadi2021ARO,colin2022cannot}.
However, this limited role constrains human involvement and the potential for domain expert~contributions.

Interacting with Large Language Models (LLMs) has become a new trend of interest in the field of Explainable Artificial Intelligence (XAI) recently. Benchmark-setting models like OpenAI's GPT series and Meta's Llama series~\cite{touvron2023llama} have revolutionized various machine learning tasks, including Human-in-the-Loop Machine Learning. %
Methods like VeRA~\cite{kopiczko2023vera} can reduce the number of trainable parameters. LoRA-Composer~\cite{yang2024lora} proposes a training-free framework designed for seamlessly integrating multiple LoRAs. Additionally, x-[plAIn] \cite{mavrepis2024xai} introduced an innovative model to make XAI more broadly accessible through a custom Large Language Model created with the ChatGPT %
 Builder. Even with these methods, the~dataset and training time are still a significant cost for training individual networks. It is critical to address the practical aspects of implementing such systems, particularly regarding prompt engineering costs and the scalability of~models.

\begin{figure}[H]
\includegraphics[width=\textwidth]{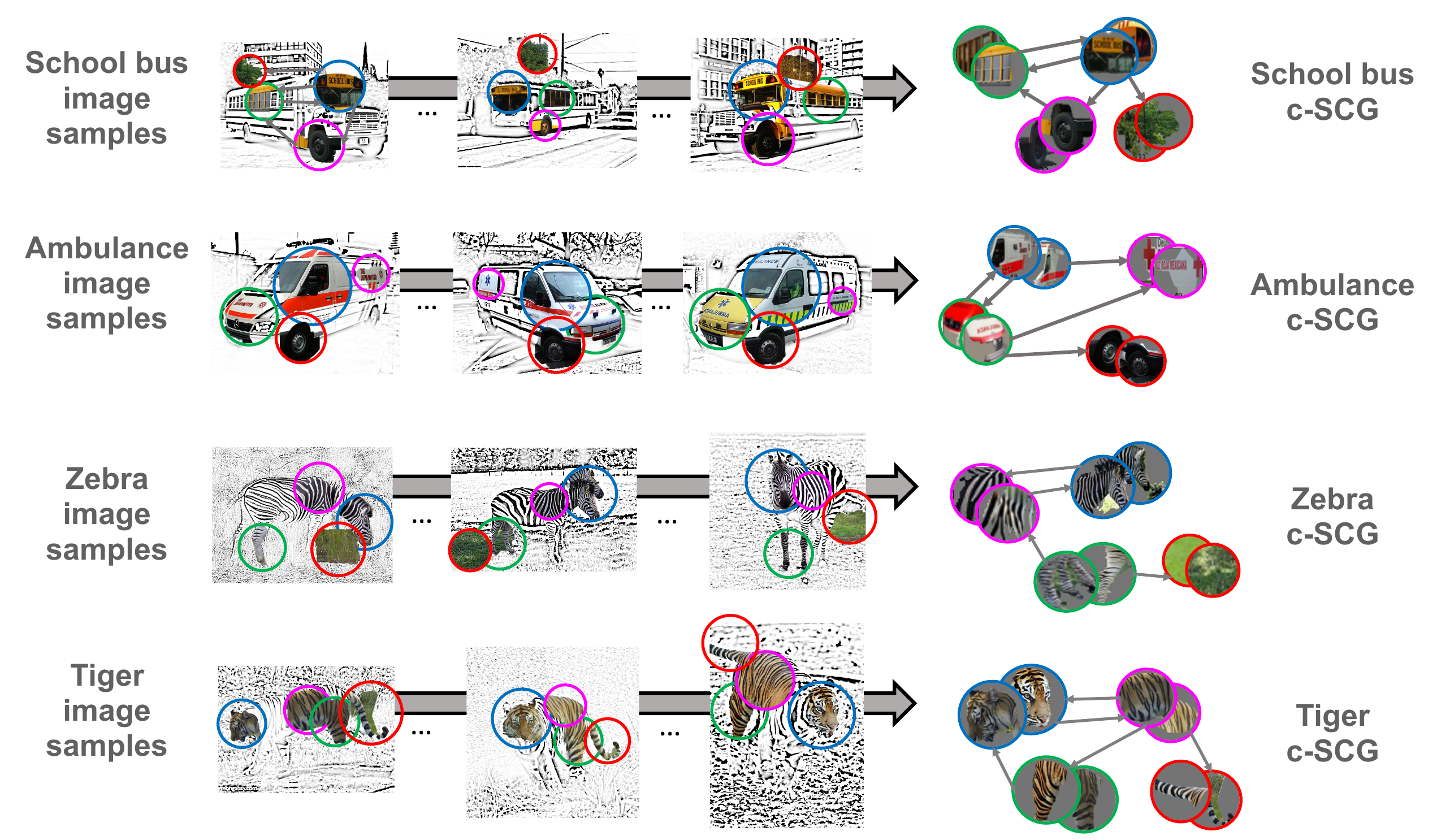}
\caption{The network-to-human %
 path in our approach shows the reasoning logic of a network to a human, using a Structural Concept Graph as ``language''. The~network used was GoogLeNet~\cite{szegedy2015going} trained on ILSVRC2012 (ImageNet) \cite{deng2009imagenet}. Four examples of object classes are shown (one per row). In~each one, we highlight the four most important visual concepts according to the original network (different colors), in~three instance images. These visual concepts are the ones that most influence the decision of the original network, as~discovered through an automated analysis of the network (visual concept extractor). Aggregating these instance-level concepts produces a class-level structural concept graph (c-SCG; rightmost column) for each object class. Each graph captures the most discriminative visual concepts or parts for that class, according to the original neural network, as~well as their relationships. The block arrows indicate the aggregation step, and~the arrows inside each c-SCG are its edges. Sometimes, the~most important concepts for the original network are wrong, possibly because of spurious correlations in the training data, or~for some other reasons detailed below (e.g., the red circle on the top row is a patch of background foliage, which may have often appeared next to school buses during training, but~actually is not part of a school bus; likewise for a patch of grass with a zebra).\label{fig:1}}
\end{figure}

To address these challenges, we introduce the Human--Network Interface (HNI) for knowledge exchange, offering the following key~contributions:
\begin{enumerate}
    \item HNI employs high-level class-specific visual concepts and their relationships to construct a class-specific structural concept graph (c-SCG) for each class of interest in an image classification task (Figure~\ref{fig:1}). The~c-SCG represents the key components (concepts; graph nodes) of an object class and their spatial relationships (graph edges). This allows both humans and networks to understand each other using the c-SCG as a common ``language'' for~interaction.

    \item Through the network-to-human path, the~network can utilize the c-SCG to present its reasoning logic in a manner that is easily comprehensible to humans. Along the human-to-network path, humans can analyze the network's reasoning logic (c-SCG) and can modify it with their prior knowledge. HNI then employs a Graph Reasoning Network and partial knowledge distillation to transfer knowledge from humans back to the original network, enabling the network to acquire new knowledge from human~input.

    \item By creating new c-SCGs or modifying existing ones, humans can teach the network to recognize previously unseen objects, thereby establishing a possible pipeline for compositional zero-shot~learning.

    \item HNI updates only the weights of the original model. For~the class-editing experiments, the~refined network has exactly the same architecture as the original, adds no parameters and no additional modules at inference time, and~can therefore be used as a drop-in replacement (in the zero-shot pilot, only the output layer gains one unit per new class). This is in contrast to adapter-based approaches, which introduce and maintain a separate set of parameters for each new capability.
\end{enumerate}

\section{Related~Work}
\unskip
\subsection{Human--AI~Interaction}
Human--AI Interaction for Machine Learning (ML) applications aims to best combine human domain expertise and the computational power of ML. To~satisfy this need, Human-in-the-Loop ML (HILML) \cite{dellermann2021future,natarajan2025human} and Interactive Machine Learning (IML) \cite{10.5555/514412.514417} have recently emerged. However, both are ML-centered methods which let humans play a ``server'' role around the ML process, from~data production through ML modeling to~model evaluation and refinement~\cite{Maadi2021ARO}. This limits human involvement and domain expert performance. ``Tell me where to look'' \cite{li2018tell} uses an explainable attention map to correct segmentation errors of the network, which is thus limited to low-level relationships. User interaction was also introduced in the image generation task: Interactive Image Generation~\cite{mittal2019interactive} can repeatedly modify images based on modifications to the scene graph while keeping the contents generated over previous steps.
In our work, we take a step toward an interface with which human users and networks can communicate, interact, and~exchange knowledge with each other more efficiently, with~no dependency on a given list of attributes. Unlike users of these methods, the~HNI user does not curate data or labels for retraining but reads the reasoning logic of the network and edits it~directly.

\subsection{Interpreting Neural~Networks}
Research on interpretability methods for neural networks has received more and more attention~\cite{9369420,gantla2025exploring}. Some methods explain a network by visualizing the correlation between each pixel of the input image and the final outputs. For~instance, CAM~\cite{zhou2016learning} and Grad-CAM~\cite{selvaraju2017grad} can generate class-specific attention maps.
Differently, several recent works focus on more human-intuitive concept-level explanations.
\citet{lapuschkin2019unmasking} employ spectral relevance analysis to uncover diverse problem-solving strategies that may be hidden by conventional performance metrics. \citet{anders2022finding} propose a scalable framework, including Class Artifact Compensation, to~detect and mitigate ``Clever Hans'' behaviors due to spurious correlations, while \citet{achtibat2023attribution} introduce Concept Relevance Propagation, which unifies local and global explanations to address both ``where'' and ``what'' questions in model decisions. \citet{binder2023shortcomings} critically examine model-randomization-based sanity checks, revealing limitations in distinguishing meaningful attributions from noise.
ACE and TCAV~\cite{ACE_NIPS2019,kim2018interpretability} proposed algorithms to extract meaningful concepts from images and then produce an understandable explanation. VRX~\cite{ge2021peek} uses visual concepts to explain a network's reasoning logic.
While these approaches yield valuable insights into a model's internal reasoning, they do not permit experts to intervene or correct that logic, leaving no direct way to align human expertise with the network's~reasoning.

Recent ``concept-based'' research provides explanations in the form of high-level human concepts~\cite{zhou2018interpretable,ghorbani2019interpretation,ACE_NIPS2019,lang2021explaining}. These methods focus on extracting or revealing important visual concepts, rather than pixels or features, to~explain the original model.
In addition, ``graph-based'' methods have been explored to interpret networks by learning explanatory graphs that reveal the knowledge hierarchy hidden inside pretrained CNNs~\cite{zhang2018interpreting,zhang2020extraction} and constructing neural prototype trees for interpretable fine-grained image recognition~\cite{nauta2021neural}.
However, these approaches do not clarify the network's reasoning logic or elucidate how spatial relationships and interactions among image regions or concepts may affect decisions. The~recently proposed visual reasoning explanation~\cite{ge2021peek} mimics the original network's reasoning logic and provides logical, easy-to-understand explanations for final decisions, but~it cannot directly influence the network's performance to achieve closed-loop interaction. X-NeSyL~\cite{diaz2022explainable} fuses deep learning representations with expert knowledge graphs to improve both performance and explainability. However, this approach requires extensive domain expertise to construct accurate and comprehensive knowledge graphs, which can be a significant limitation in~practice.

Closest in spirit to our work are Concept Bottleneck Models (CBMs) \cite{koh2020concept} and their extensions~\cite{yuksekgonul2023posthoc,zarlenga2022concept}, which route a network's prediction through a layer of human-interpretable concepts so that a user can inspect, and~directly intervene on, the~concept activations of a given input. HNI differs in four respects. First, the~concepts are discovered automatically from the trained network itself, rather than annotated in advance~\cite{koh2020concept} or drawn from an external concept bank~\cite{yuksekgonul2023posthoc} or a language model~\cite{yang2023language}, so no concept labels are required. Second, the~c-SCG explicitly represents the spatial--structural relationships between concepts, which CBMs do not model. Third, interventions are made once, at~the class level, on~a single graph per class, instead of on the concept activations of individual test instances. Fourth, the~corrected logic is distilled back into the original architecture, so the deployed model remains a standard classifier with no concept bottleneck at inference~time.

\subsection{Human Alignment in Cognitive~Science}
Recent research has increasingly emphasized the importance of aligning neural network representations with human cognitive structures. \citet{muttenthaler2023} show that while model scale and architecture play a minor role, the~training dataset and objective function are critical in shaping how well network representations mirror human similarity judgments---highlighting that certain human concepts (e.g., food and animals) are naturally well-represented, whereas others (such as royal or sports-related objects) are not.
In an applied context, \citet{demircan2024evaluating} evaluate the alignment between human learning trajectories and neural network representations in image-based tasks, finding that factors such as training dataset size and contrastive multimodal training are crucial for models to generalize in a human-like manner. \citet{yang2020graphbasedinteractivereasoninghumanobject} propose a graph-based interactive reasoning approach for human--object interaction detection and illustrate how leveraging interactive semantic graphs can capture complex relationships akin to human reasoning, thereby furthering the goal of human alignment in AI. Our work differs in that the alignment is not merely measured but edited: Humans directly rewrite the network's concept-level reasoning through the~c-SCG.

\subsection{Graph Neural~Networks}
Graph Neural Networks (GNNs) are deep learning methods that operate on graph domains and learn to represent graph nodes, edges, or~subgraphs by low-dimensional vectors~\cite{zhou2021graph}.
Considering the trackable information-communication properties of GNNs, researchers have adopted GNNs as a tool for reasoning tasks such as VQA~\cite{norcliffe2018learning}, scene understanding~\cite{li2017scene}, and~semantic explanations~\cite{ge2021peek}. In~this work, we use a GNN-based Graph Reasoning Network (GRN) as the bridge between networks and humans. It takes structural concept graphs as input and transfers knowledge with the network through knowledge distillation.

\subsection{Zero-Shot~Learning}
Zero-shot learning aims to train a classifier that can classify testing instances that belong to classes that were never seen before. Existing works include using the one-versus-rest solution~\cite{verma2017simple}, synthesizing pseudo instances of the unseen class~\cite{guo2017synthesizing}, projecting feature space instances and semantic space prototypes into a common space~\cite{palatucci2009zero}, and~using a similar seen class as the positive instance of the unseen class~\cite{gan2016recognizing}. \citet{huynh2020compositional} conduct compositional zero-shot learning by using a feature composition framework to extract and combine features of attributes to construct fine-grained attributes for unseen classes. \citet{jia2021towards} use active zero-shot learning which promotes human--AI teaming by actively modifying the class-attribute matrix. However, such attribute labels may not always be available in real-world scenarios. Here, we propose a new pipeline with HNI, which makes no assumption about the availability of attribute labels: Humans help build the understanding of the new class using learned visual concepts and structure. Then, HNI transfers the knowledge of the unseen class back to the~network.

\section{Materials and~Methods}
\begin{figure}[H]
\begin{adjustwidth}{-\extralength}{0cm}
\centering
\includegraphics[width=\fulllength]{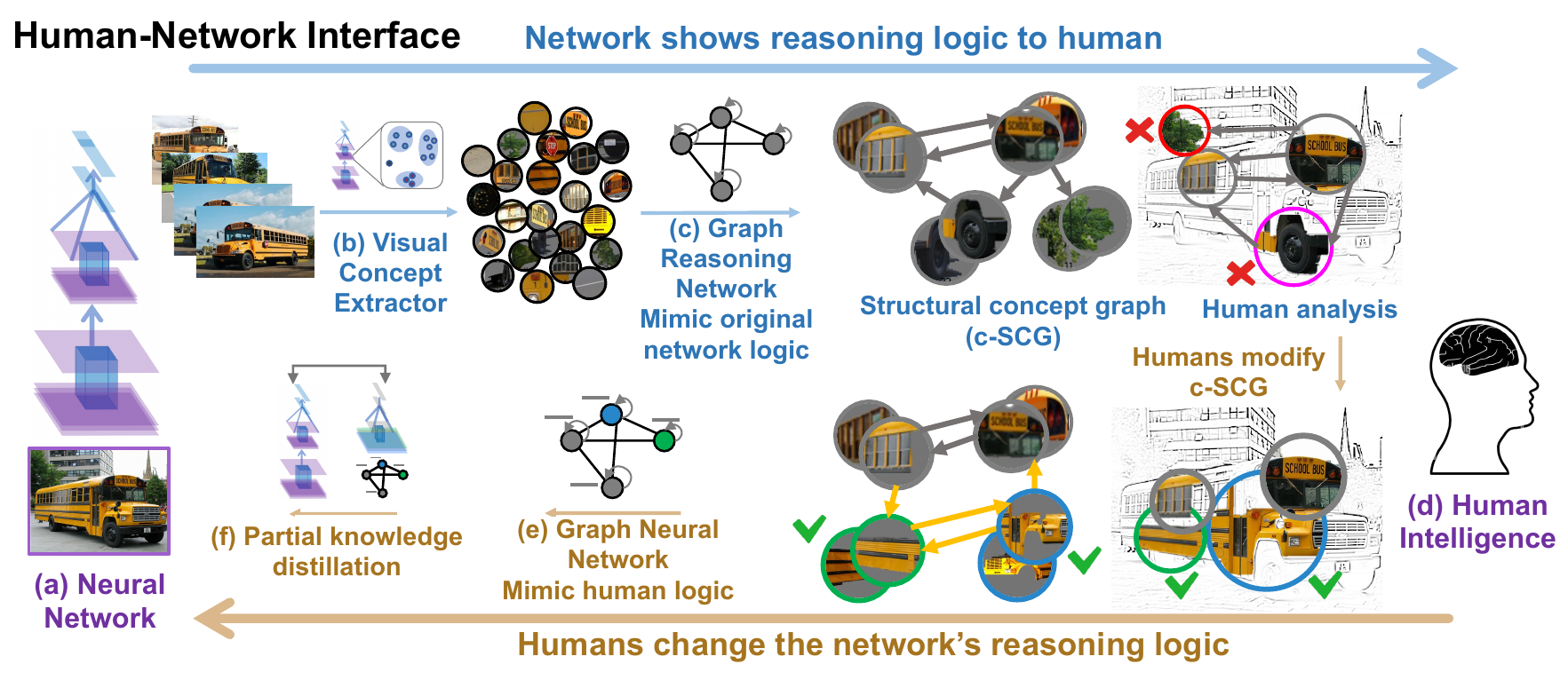}
\end{adjustwidth}
\caption{Pipeline %
 for the proposed Human--Network Interface. The top arrow%
{}, in blue, represents the network-to-human path, which shows the reasoning logic of the original network (a%
{}) to a human, using structural concept graphs (SCGs) as a language. It consists of a Visual Concept Extractor (b), which discovers the most important visual concepts for the network, and~a Graph Reasoning Network (GRN; (c)), which aggregates and summarizes concepts and their relationships from many training images into a single class-level structural concept graph (c-SCG) for each class. The bottom arrow, in brown, represents the human-to-network path, which changes the network's decision making through human intervention. This is made easy and intuitive by allowing humans to interact with the c-SCG. This path consists of three steps: (1) humans (d) inspect and possibly change a given c-SCG, using their common sense, domain knowledge, and~understanding of how spurious correlations may cause errors, to~fix errors in the c-SCG. For~example, at~the top right, tree foliage was used by the original network to recognize school buses, but~this is likely a spurious correlation in the training set (many school buses were shown in front of trees); conversely, a~wheel was used by the original network, but~is not ideal because it is not discriminative of other wheeled vehicles. Humans can choose to substitute these visual concepts with others from the pool extracted by the Visual Concept Extractor, initially ranked less important by the network. Humans can also modify the edges of the c-SCG, to~add, remove, or~correct relationships between visual concepts. Red crosses mark the concepts that the human removes, and~green check marks the concepts chosen to replace them. (2) The framework then trains a new GRN with human logic (e), and (3)~transfers human knowledge to the original network by partial knowledge distillation (f). The~revised network has exactly the same structure as the original, but~its weights have been modified following the human interaction. We show in our results that this pipeline is effective at rapidly (in terms of human effort) and interactively correcting network~mistakes.\label{fig:2}}
\end{figure}

Our proposed Human--Network Interface (HNI) to bridge the interaction between humans and neural networks is visually summarized in Figure~\ref{fig:2}. There are two main paths, described in Sections~\ref{sec:n2h} and~\ref{sec:h2n}; implementation details are given in Section~\ref{sec:impl}.

\unskip

\subsection{Network-to-Human~Path}
\label{sec:n2h}
\begin{figure}[H]
\begin{adjustwidth}{-\extralength}{0cm}
\centering
\includegraphics[width=\fulllength]{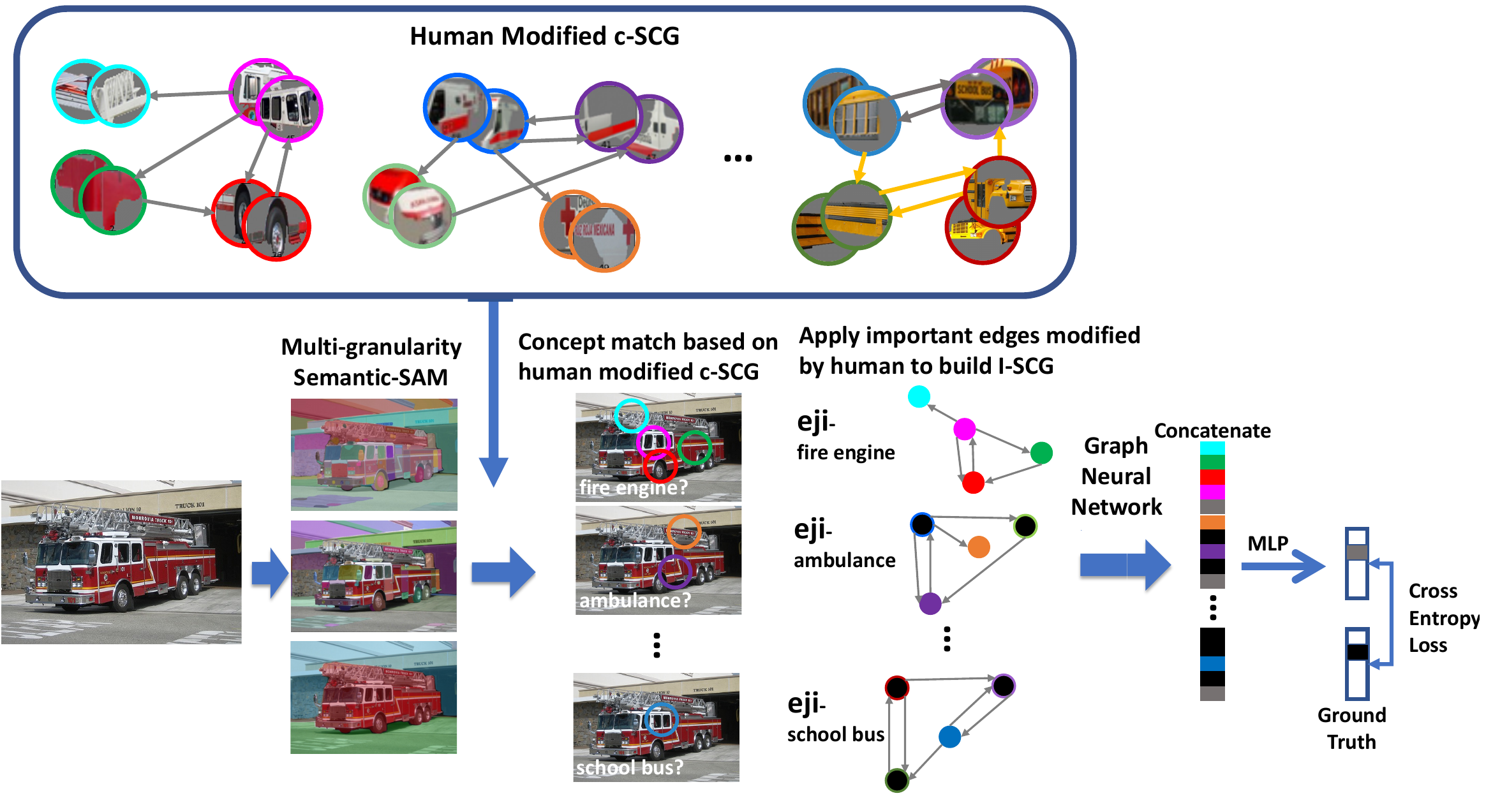}
\end{adjustwidth}
\caption{Pipeline %
 for building a c-SCG that reveals the reasoning logic for each class of interest of the original network, and~for training the GRN on the resulting graphs. The~same pipeline is reused in the human-to-network path, with~the human-modified c-SCG as the template (Section~\ref{sec:grn-human}). Given an input image $I$, we conduct multi-granularity semantic segmentation (step 1) and concept matching (step 2). In~the concept matching step, we attempt to match the c-SCG of each class of interest to the concepts extracted from the current input image. Color circles represent the matched concepts for each class of interest. Subsequently, the~GRN aggregates all matched concepts and uses those to support its~predictions. The yellow arrows in the top box are the edges modified by the human.\label{fig:3}}
\end{figure}

The network-to-human path exposes the network's reasoning logic, the~network's understanding of each class, represented as a class-specific Structural Concept Graph (c-SCG).
Each c-SCG is bound to one class (Figure~\ref{fig:2} shows the c-SCG of the school bus class). In each graph, the nodes represent the visual concepts that the original network considered most important in identifying the class of interest, and~edges represent the pairwise structural relationships (dependencies) between concepts. Throughout the paper, SCG refers to this graph representation in general, c-SCG to the single graph that describes one class, and~I-SCG to the graph built for one image using a c-SCG as a template. As~shown in Figure~\ref{fig:2} (top), given a trained network, we use two main steps to explain the reasoning logic of the network to human users:

(1) We use the Visual Concept Extractor (VCE)%
{} to discover representative visual concepts for each class of interest. The~detailed procedure follows the method in~\cite{ge2021peek}: To discover concepts for each class, we collect 50 to 100 images of the class. We first use top-down gradient attention (Grad-CAM~\cite{selvaraju2017grad}) to constrain the relevant regions for concept proposals to the foreground segments, thereby ruling out irrelevant background patterns for this class.
Then, we follow a workflow similar to that in the ACE paper~\cite{ACE_NIPS2019}, which includes image segmentation, feature extraction, and~clustering patches in latent space to obtain concept candidates. These candidates are then sorted based on an importance score using a method akin to that in~\cite{kim2018interpretability}. The~primary distinction between our method and ACE lies in our use of Semantic SAM~\cite{li2023semantic} for segmenting the input images and generating concept candidates. This approach yields better concept candidates due to the rich semantic content provided by Semantic SAM (as shown in Figure~\ref{fig:3}, step 1).
After that, we obtain the concept pool (each concept is represented by one mean feature vector, sorted by importance score) for each class. Each pool will serve as a source of concept candidates when human users modify concepts (nodes) for~the c-SCG.

(2) We use the Graph Reasoning Network (GRN) to mimic the decision-making process of the original network with knowledge distillation~\cite{hinton2015distilling}. Specifically, we distill the reasoning logic of the original network into a graph-based network, GRN, which uses more interpretable visual concepts. As~a Graph Neural Network (GNN)-based network, GRN takes a graph as input but makes decisions similar to those of the original network (CNN). During~knowledge distillation, to~train GRN based on the built c-SCGs (one for each of $n$ classes of interest), we need to establish connections between training images and the~c-SCGs.

To build a c-SCG that reveals the reasoning logic for each class of interest of the original network, we select the $k$ most important concepts ($k$ = 4 in our experiments) and their mean feature vectors as nodes, as~well as edges between them. Figure~\ref{fig:1} shows the c-SCG which represents the understanding of each class by the original network. Each directed edge in an SCG $\text{edge}_{ji} = (v_j, v_i)$ has two attributes: (1) representation of the spatial structural relationship between nodes and (2) dependency $e_{ji}$ (a trainable scalar) between concepts $v_i$ and $v_j$. The~edge features can reveal the importance of interactions between visual concepts that may be crucial for the final decision. The c-SCG extracts the relationships between visual concepts during training (next step) and incorporates them as edge features in the c-SCG. By~showing the c-SCG for each class of interest, the~network-to-human path provides easy-to-understand insights for human users on the reasoning process of the network, which is also a foundation for the human-to-network path. The~graph is fully connected at the beginning (each edge carrying a structural relationship and a dependency), and~then, using the learning in the following step 2, we select and only keep the important~edges.

After we generate the c-SCG, we create, for~each training image $I$, a~set of up to $n$ image-level structural concept graphs (I-SCGs). Each I-SCG is computed from both the training image $I$ and one of the $n$ c-SCGs:
Given the input image $I$, we use Semantic SAM for multi-granularity segmentation to break the image into patches, which become the concept candidates.
In the concept matching step (Figure~\ref{fig:3}, step 2), for~each class of interest $c$, we match features of the segmented patches
to the stored anchor representations (i.e., mean feature vectors) of the top $k$ concepts deemed important for $c$ using cosine similarity, assigning each concept the most similar patch.
An I-SCG for class $c$ is then constructed based on the template from the c-SCG of class $c$. Here, the I-SCG uses patch features instead of the concept anchor features as node features, and we calculate the edge features based on the spatial relationship between the matched concepts in image $I$. This way, we generate $n$ I-SCGs for the input image $I$, one per class of interest.
GRN takes the I-SCGs as input, and~we use knowledge distillation to transfer the decision-making logic of the original network to GRN. Using SCG to effectively reveal the original network's reasoning logic has been validated with extensive experiments in~\cite{ge2021peek}, in~which the authors evaluated the logical consistency and faithfulness between the SCG explanation and the original network. We note, however, that the c-SCG is a concept-level surrogate of the original network's behavior, obtained by distillation, rather than a direct description of its internal mechanism; the faithfulness of this surrogate for the concept extraction pipeline and datasets used here is measured in Section~\ref{sec:fidelity}.

\subsection{Human-to-Network~Path}
\label{sec:h2n}
The human-to-network path transfers human knowledge to the network, in~order to improve the original network's performance and generalizability. There are three main steps: (1) The user modifies the c-SCG: After understanding the network's reasoning logic with the network-to-human path, users can verify whether the decision logic is reasonable or consistent with their understandings. If~not, human users are able to actively correct the decision logic by updating the c-SCG (e.g., deleting a visual concept and changing the structural relationship between concepts) efficiently. (2) To represent human-modified logic, we use the modified c-SCG as a template to automatically rebuild I-SCGs for images, and~we train a new Graph Reasoning Network (GRN), with~ground-truth image labels. (3)~To let the original network learn human-modified logic, we propose partial knowledge distillation to transfer the logic of GRN, which has incorporated the knowledge and prior from human users, back to the original network. We describe the three steps in detail in the following~subsections.

\subsubsection{Human Modifies~c-SCG}

\begin{figure}[H]
\includegraphics[width=\textwidth]{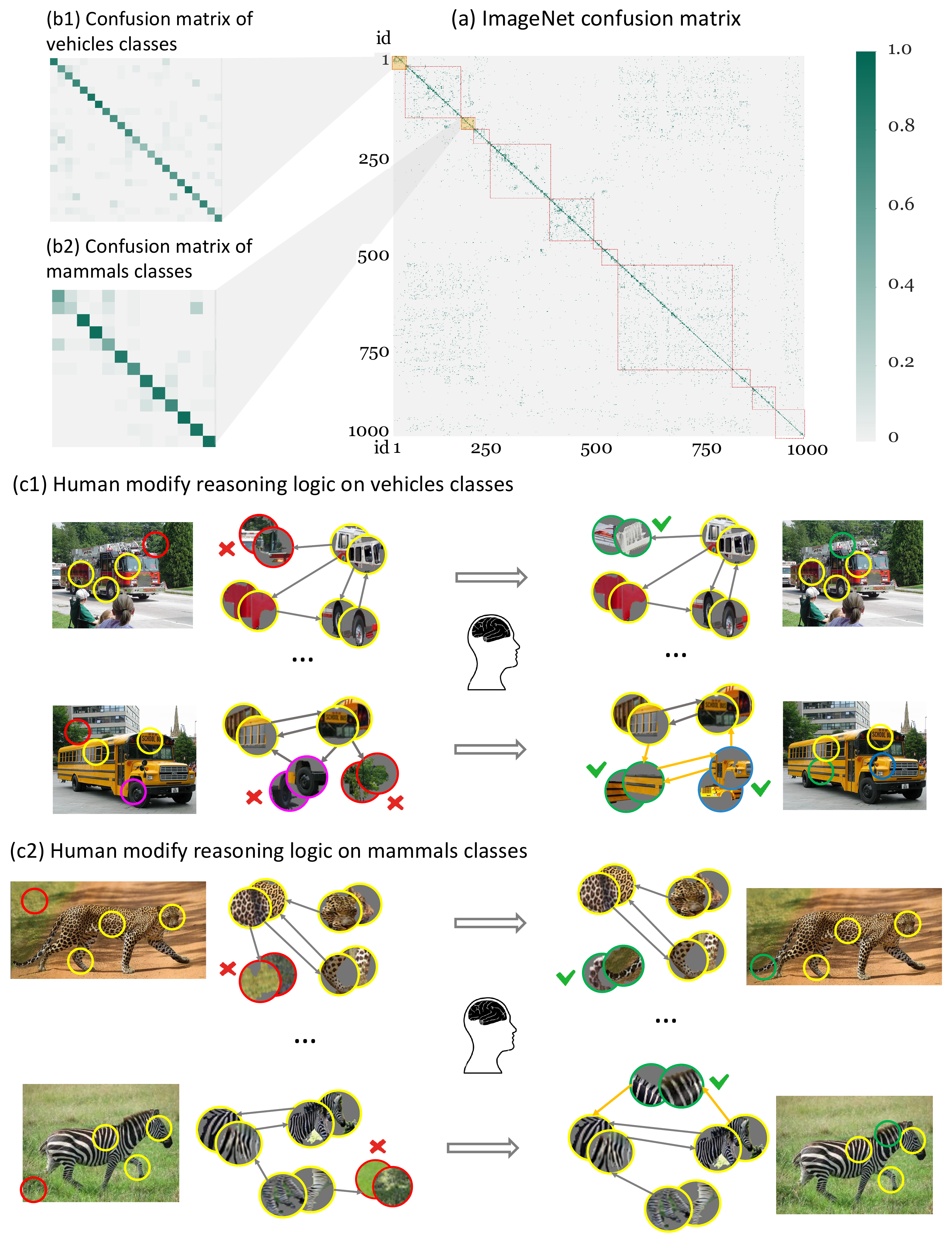}
\caption{Humans %
 can improve a network's performance with HNI. We conduct large-scale experiments on the ImageNet dataset, which contains 1000 real-world classes.
(\textbf{a}) Confusion matrix of a 1000-class original GoogLeNet image classification network trained on ImageNet. Most of the errors are within each of 12 super-classes that correspond to groups of related classes (e.g., mammals, vehicles, and birds). (\textbf{b1},\textbf{b2}) Close-up of the confusion matrix for two of these super-classes, the~vehicle classes (\textbf{b1}) and the 13 mammal classes (\textbf{b2}), where confusions are concentrated.
For each chosen class, the~network-to-human pass was used to show the reasoning logic of the original network as a c-SCG to a human operator, who then modified that logic for the vehicle classes (\textbf{c1}) and for the mammal classes (\textbf{c2}). The~operator spotted and corrected any reasoning errors of the network. The~human-to-network pass then distilled the human-modified logic back to the original network with the help of a graph neural network and partial knowledge distillation. In~(\textbf{c1},\textbf{c2}), red crosses mark the concepts that the operator removed, green check marks the concepts that the operator added, and~the yellow arrows are the edges modified by the operator.\label{fig:4}}
\end{figure}

The network's understanding of any specific class can be shown as a single c-SCG: The nodes (visual concepts) represent the crucial visual evidence or clue for the network to identify this class; the edges encode the structural relationships and dependencies between concepts. After~understanding the meaning of the c-SCG, human users can intuitively make modifications to c-SCGs (e.g., removing the incorrect nodes/edges) based on their knowledge or other priors, in~order to improve the network's performance. There are two main types of modification: node modifications and edge modifications, corresponding to changing the visual concepts and the relationships between concepts, respectively. The bottom path in Figures~\ref{fig:2} and \ref{fig:4}(c1,c2) show examples of human users modifying~c-SCGs.

Node (concept) modification:%
{} Human users can identify spurious concepts in the c-SCG. \mbox{Figure~\ref{fig:4}(c1)} shows an example of node modification. In~some cases, nodes may be irrelevant to the class of interest (e.g., a~background object always appears together with the object of interest; see the branch and the fire engine), or~not representative/unique (e.g., an~object part that is common among many classes; see the wheel in different vehicle classes).
To substitute concepts of these two kinds with more representative and discriminative ones, human users can go back to the concept pool extracted by the VCE in the network-to-human path and select better visual concepts to improve the c-SCG (Figure~\ref{fig:4}(c1,c2)).

Edge (concept relationship) modification:
Edges shown by the c-SCG are the important dependencies selected based on the values of $e_{ji}$.
Humans can modify them to remove non-stable or independent relationships between concepts. This may happen when substantial biases exist in training, as~the network may discover, in~the training set, stable and dependent relationships between concepts which in fact do not always hold in real-world scenarios (e.g., the~relative position of a cheetah's body and tail in Figure~\ref{fig:4}(c2)). Human users can remove this edge from the c-SCG to correct the bias.
In practice, modifications of nodes and edges can happen simultaneously to handle more complex~situations. Note that to modify the decision reasoning logic for one class, human users only need to modify the corresponding c-SCG (one graph with $k=4$ nodes per class): e.g.,~they can substitute one concept with another from the pool, or~add/delete edges. They do not need to modify the image-level I-SCG for every training image. After~users update the c-SCG, our framework automatically applies this modification to all image-level I-SCGs.
Human modification of c-SCGs is the first step in the human-to-network path, where our framework provides an intuitive way for human users to convert their knowledge, common sense, and~priors into a description in the same language that our framework uses. Next, we will show how the knowledge of human users can be transferred back to the network in the following~subsections.

\subsubsection{Training the Graph Reasoning Network (GRN) with Human~Logic}
\label{sec:grn-human}
Typically, the~set $S_{I}$ of classes that require human intervention is a subset of the set $S$ of all classes ($S_{I} \subset S$).
This setting is flexible and efficient: No matter how many classes the original network can predict (e.g., 1,000 classes in ImageNet), users may only want to modify the logic of a small subset of classes in question (e.g., some vehicles are easily confused with each other). In~this case, we build a GRN that targets the logic of these classes only, which is more efficient for users.
For each class of interest $c \in S_{I}$, the~network-to-human path reveals its reasoning logic c-$SCG^{c}_{network}$. After~human analysis and modification, some classes may have updated c-SCGs, c-$SCG^{c}_{H}$, which incorporate the human user's knowledge. A c-SCG as a class representation cannot produce final decisions by itself; hence we reuse the GRN from the network-to-human path to infer a~prediction.

The pipeline for training the GRN with the c-SCG updated by human users is the same as the one shown in Figure~\ref{fig:3}, except~that the c-SCG used as a template now incorporates the human modifications.
Given an input image $I$, the~first two steps of the processing (multi-granularity segmentation and concept matching to build an I-SCG) are the same as those used to train the GRN in the network-to-human path, while the objective is different. Here, our goal is to obtain better performance by incorporating human user knowledge. The~matched I-SCGs go through the graph convolution backbone and MLP in GRN and finally predict the image label with cross-entropy loss as the objective function.
The trained GRN can then produce decisions based on human-corrected reasoning logic because the input I-SCGs are derived from c-$SCG^{c}_{H}$.

\subsubsection{Transfer Reasoning Logic to Network with Partial Knowledge~Distillation}
The last step is to transfer the user-updated reasoning logic and knowledge in GRN back to the original network.
To avoid catastrophic forgetting and negative impact on the classification performance of other classes, we developed partial knowledge distillation, a~new knowledge transfer method that extends knowledge distillation~\cite{hinton2015distilling} to two teachers responsible for complementary sets of~classes.

\begin{figure}[H]
\begin{adjustwidth}{-\extralength}{0cm}
\centering
\includegraphics[width=16.0cm]{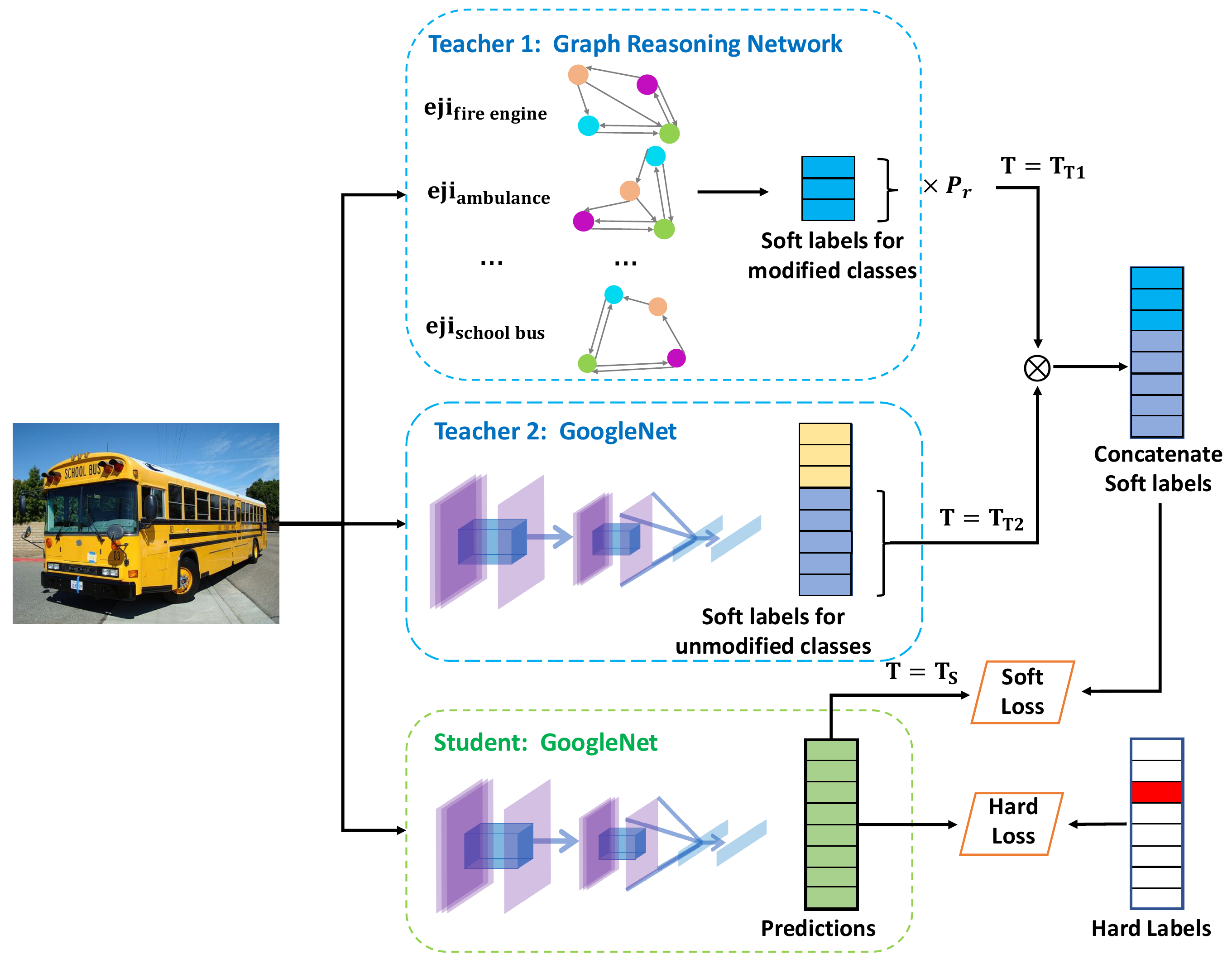}
\end{adjustwidth}
\caption{The pipeline of Partial Knowledge Distillation.%
{} Different from traditional knowledge distillation, partial knowledge distillation adopts two teachers with different expertise: GRN (teacher 1) focuses on classes of interest (6 classes in this example), and~the fixed original network (teacher 2) focuses on the remaining classes (the classes we do not want to change, 14 classes in this example). After~distillation with different temperatures and concatenation, we can use both soft labels and hard labels to train the student~model. The~symbol $\otimes$ denotes concatenation. Blue cells are the soft labels of the modified classes from teacher 1, purple cells are those of the unmodified classes from teacher 2, and~the yellow cells of teacher 2 are not used; the~red cell marks the ground-truth class in the hard labels.\label{fig:6}}
\end{figure}

Figure~\ref{fig:6} illustrates the process of partial knowledge distillation to transfer the human user's knowledge from GRN back to the original network. Modified classes $S_{I}$ are a subset of all classes $S$. For~the set of unmodified classes $S_{U} = S \setminus S_{I}$, we want to maintain their reasoning logic while we update that of $S_{I}$ in the original network. Hence, two teacher models provide soft labels together.
GRN $Net_{T1}$ provides the probabilities of modified classes; the original network $Net_{T2}$ with \textit{fixed} parameters provides the probabilities of unmodified classes. The~student model $Net_{S}$ shares the same architecture as the original network and is initialized with the weights of the original network. Formally, the~overall loss during partial knowledge distillation is as follows: %
\begin{equation}\label{Eq.1}
	L=\alpha L_{soft} + \beta L_{hard},
\end{equation}
where $\alpha$ and $\beta$ are the weightings of the two terms during distillation. For~the soft-label term:
\begin{equation}\label{Eq.2}
	L_{soft} = -\sum_{c=1}^{N} \hat{p}_{c}^{T_{T}} \log(q_{c}^{T_{S}}); \qquad
	q_{c}^{T_{S}} = \frac{\exp(z_{c}/T_{S})}{\sum_{c'=1}^{N} \exp(z_{c'}/T_{S})},
\end{equation}
where $\hat{p}_{c}^{T_{T}}$ denotes the probability value of class $c$ in the combined soft label from the two teacher models, whose temperatures are $T_{T1}$ and $T_{T2}$; the superscript $T_{T}$ stands for both. $q_{c}^{T_{S}}$ denotes the probability value of class $c$ in the student prediction vector with temperature $T_{S}$. $N = |S|$ denotes the number of classes in the original network. For~$q_{c}^{T_{S}}$,
$z_{c}$ denotes the logits of $Net_{S}$, which are the unnormalized predictions. The~combined soft label $\hat{p}^{T_{T}}$ is the combination of two soft labels $p^{T_{T1}}$ and $p^{T_{T2}}$ from two teacher models $Net_{T1}$ and $Net_{T2}$. $p^{T_{T2}}$ is a vector with length $N$, $p^{T_{T2}} \in \mathbb{R}^N$, while $p^{T_{T1}}$ is a vector with length $n$, $p^{T_{T1}} \in \mathbb{R}^n$, where $n = |S_{I}|$ denotes the number of classes in the GRN, which is also the number of modified classes. The variables $v^{1}_{c}$ and $v^{2}_{c}$ denote the logits of the teacher models $Net_{T1}$ and $Net_{T2}$, respectively:
\begin{equation}\label{Eq.3}
    \hat{p}_{c}^{T_{T}}=\left\{
    \begin{aligned}
    &p_{c}^{T_{T1}}\, Pr, & c \in S_{I} \\
    &p_{c}^{T_{T2}}, & c \in S_{U}
    \end{aligned} \right.
\end{equation}
\begin{equation}\label{Eq.3b}
	\text{s.t.} \quad p_{c}^{T_{T1}} = \frac{\exp(v^{1}_{c}/T_{T1})}{\sum_{c'=1}^{n} \exp(v^{1}_{c'}/T_{T1})}, \qquad
	p_{c}^{T_{T2}} = \frac{\exp(v^{2}_{c}/T_{T2})}{\sum_{c'=1}^{N} \exp(v^{2}_{c'}/T_{T2})},
\end{equation}
in which $Pr \in (0, 1]$. To~obtain the combined soft label $\hat{p}_{c}^{T_{T}}$, we first compute the sum of the probabilities of all classes of interest in $p^{T_{T2}}$. $Pr = \sum_{c \in S_{I}} p_{c}^{T_{T2}}$, which represents the probability proportion of the $n$ modified classes with respect to~all classes $N$ in the original network $Net_{T2}$. We then replace the value of each class of interest in $p^{T_{T2}}$ with the scaled value in $p^{T_{T1}}$ to form the combined soft~label.

The prediction of teachers may be erroneous, and~we use ground-truth labels as hard labels to impose stronger constraints on $Net_{S}$, correcting these errors from teacher models:
\begin{equation}\label{Eq.4}
	L_{hard} = -\sum_{c=1}^{N} g_{c} \log(q_{c}^{1}),
\end{equation}
where $g_{c}$ denotes the ground-truth label for class $c$, and $q_{c}^{1}$ is the probability value of class $c$ in the student prediction vector at a temperature of 1. Equation~(\ref{Eq.1}) transfers knowledge from GRN back to the original~network.

To summarize, we use the Graph Reasoning Network (GRN) in both the network-to-human path and human-to-network path (Figure~\ref{fig:2}) with the same structure. In~the network-to-human path, GRN simulates the reasoning logic of the original network with knowledge distillation. In~the human-to-network path, after~human users modify the c-SCG for classes of interest, GRN uses the modified c-SCG to automatically derive I-SCGs for each image. These graphs are used to train the GRN using ground-truth labels (Figure~\ref{fig:3}). Once the training of GRN is done, we transfer the knowledge of GRN back to the original network, for~which we proposed partial knowledge distillation, where the newly trained GRN becomes the teacher model to train the original network using GRN's outputs as soft labels (Figure~\ref{fig:6}). We summarize the input/output details of the HNI pipeline and each module/process in Table~\ref{table-sum}.

\begin{table}[H]
\caption{Input and output summary of the whole HNI pipeline and each module/process.\label{table-sum}}
\begin{adjustwidth}{-\extralength}{0cm}
\footnotesize
\begin{tabularx}{\fulllength}{lLl}
\toprule
\textbf{Module/Process/Pipeline} & \textbf{Input/Collaborator} & \textbf{Output} \\
\midrule
Human--Network Interface (HNI) Pipeline & Original network & Modified~network \\
1 Network-to-human path & Original network & c-SCG, reasoning logic~explanation \\
1.1 Visual Concept Extractor (VCE) & Original network, 50 to 100 images for each class & Important visual concepts for each~class \\
1.2 Image-level SCG (I-SCG) building & Original network, images, visual concepts & I-SCG \\
1.3 Graph Reasoning Network (GRN) & Original network, image-level SCG (I-SCG) & GRN (mimics original network), c-SCG \\
2 Human-to-network path & Original network, class-specific SCG (c-SCG) & Modified~network \\
2.1 Human-involved logic modification & c-SCGs & Human-modified c-SCG \\
2.2 GRN independent training & I-SCG built with human-modified c-SCG & GRN with human reasoning~logic \\
2.3 Partial knowledge distillation & Original network ($Net_{S}$), GRN ($Net_{T1}$), original network (fixed) ($Net_{T2}$), training images & Modified~network \\
\bottomrule
\end{tabularx}
\end{adjustwidth}
\end{table}
\unskip

\subsection{Implementation~Details}
\label{sec:impl}
\unskip

\subsubsection{Human~Experiment}
Human experiments used a web-based interface to show the original reasoning of the network (c-SCG with the top 4 visual concepts) and also an additional 21 top-ranked visual concepts. Participants were first asked to select the best 4 visual concepts out of the total pool of 25. They were instructed that, in~some cases, the~original 4 concepts chosen by the network may already be the best ones, but~in other cases, they might contain some errors (e.g., a patch of grass for the zebra class as shown in Figure~\ref{fig:1}). After~selecting concepts, participants were shown the edges in the original c-SCG and were asked whether they wanted to modify them to change the importance of relationships between concepts (additional details in Appendix~\ref{sec:human}).

\subsubsection{Concept~Matching}
In the multi-granularity segmentation step, to~extract features for each patch resulting from image multi-granularity segmentation, we resize the patch and use the original network to compute features after a specific layer, e.g.,~the ``layer4.1.conv2'' layer of ResNet-18~\cite{he2016deep}. For~each discovered concept, we store the mean vector of all patches belonging to this concept as an anchor for future concept matching given any~image.

In the concept matching step (as shown in Figure~\ref{fig:3}, step 2), for~each class of interest $c$, we match candidate features to the stored anchors (mean concept vectors) of the top $k$ concepts in the concept pool, and~we construct an I-SCG for image $I$ and class $c$, based on the cosine similarity between image patch features and concept anchor features: Each of the top $k$ concepts is assigned the patch whose feature is most similar to its~anchor.

\subsubsection{Graph Reasoning~Network}
\label{sec:GRN}
The network architectures of the Graph Reasoning Network ($GRN$) are shown in Table~\ref{tab:supp1}. $GRN$ consists of two parts, Graph Neural Network $G$ and Embedding Network $E$. $G$ takes $n$ hypotheses $h$ %
 $= \{h_1,h_2,\ldots,h_n\}$ (each hypothesis $h_{i}$ is in the form of an I-SCG, and~each I-SCG has $m_n$ nodes as well as $m_e$ edges) as input, and~outputs $n$ feature vectors ($G(h_{i})$) which concatenate all updated node and edge features of $h_{i}$. In~$G$, we use class-specific $e^{c}_{ji}$ for different hypotheses in each GraphConv layer. $E$ concatenates all $n$ feature vectors from all the hypotheses into a long vector and maps it into an $n$-dimensional vector (1 $\times$ $n$) with a 4-layer MLP, where $n$ is the number of classes of interest. ``node'' denotes a node feature, ``edge'' denotes an edge feature, ``GraphConv'' is a graph convolutional layer, ``ReLU'' denotes the ReLU activation function, ``BN'' denotes batch normalization, and~``FC'' denotes a fully connected~layer.

\begin{table}[H]
\caption{Network architectures of the Graph Reasoning Network $GRN$ ($l$ is the length of a node feature, $m_n$ is the number of nodes in each I-SCG, $m_e$ is the number of edges in each I-SCG, and~$n$ is the number of classes of interest).\label{tab:supp1}}
\setlength{\tabcolsep}{7mm}
\begin{tabularx}{\textwidth}{lll}
\toprule
\textbf{Part} & \textbf{Input \boldmath{$\rightarrow$} Output Shape} & \textbf{Layer Information}\\
\midrule
$G$ & node: ($l \rightarrow 64$); edge: ($4 \rightarrow 5$) & GC-($e^{c}_{ji}$), ReLU, BN \\
    & node: ($64 \rightarrow 32$); edge: ($5 \rightarrow 5$) & GC-($e^{c}_{ji}$), ReLU, BN\\
    & node: ($32 \rightarrow 32$); edge: ($5 \rightarrow 5$) & GC-($e^{c}_{ji}$), ReLU, BN\\
    & node: ($32 \rightarrow 32$); edge: ($5 \rightarrow 5$) & GC-($e^{c}_{ji}$), ReLU, BN\\
    & node: ($32 \rightarrow 32$); edge: ($5 \rightarrow 5$) & GC-($e^{c}_{ji}$), ReLU, BN\\
\midrule
$E$ & $((32 m_n + 5 m_e) \times n) \rightarrow (128)$ & FC-$((32 m_n + 5 m_e) \times n, 128)$\\
    & $(128) \rightarrow (64)$ & FC-(128, 64)\\
    & $(64) \rightarrow (32)$ & FC-(64, 32)\\
    & $(32) \rightarrow (n)$ & FC-(32, $n$)\\
\bottomrule
\end{tabularx}
\end{table}
\unskip

\subsubsection{Partial Knowledge~Distillation}
\label{sec:append_dis}
For all partial knowledge distillation experiments in the human-to-network path, we use SGD with an initial learning rate of 0.1, which is multiplied by 0.1 every 30 epochs.
The batch size is 4, the~coefficient of $L_{soft}$ ($\alpha$) is 2.5, and the~coefficient of $L_{hard}$ ($\beta$) is 1. For~the concept modification experiments, including combined node and edge modification (\mbox{Sections~\ref{sec:res-six} and~\ref{sec:res-imagenet}}), we use $T_S=1, T_{T1}=1.5, T_{T2}=1$. For~the edge (concept relationship) modification experiment (Section~\ref{sec:edges}), we use $T_S=2, T_{T1}=2$. For~zero-shot learning experiments (Section~\ref{sec:2.3}), we use $T_S=1.5, T_{T1}=1.5$. We use knowledge distillation to train the original model for 100 epochs. For~the hard-label fine-tuning baselines of Section%
~\ref{sec:res-imagenet}, we train the original GoogLeNet with the same learning-rate decay (multiplied by 0.1 every 30 epochs) and number of epochs, but~with a lower initial learning rate of 0.01, $\alpha = 0$ and $\beta = 1$, on~the 16,900 ImageNet training images of the 13 mammal classes plus 17 randomly chosen training images of each of the other 987 classes (16,779 images, the~same set for all runs), so that the other classes are also represented in the hard labels. For~the experiment on CUB-200-2011 (Section~\ref{sec:2.3}), we use $T_S=1.5, T_{T1}=4, T_{T2}=1$, an~initial learning rate of 0.01 that is multiplied by 0.1 every 10 epochs, a~batch size of 64, and~30 epochs, with~the soft-label term only ($\beta = 0$). The~accuracies with and without HNI are means of three runs with the random seeds 0, 1, and~2, and~the control with random compositions was run~once.

\subsubsection{Post Hoc CBM~Baseline}
\label{sec:pcbm}
For the post hoc CBM of Section~\ref{sec:res-imagenet}, we followed the procedure of~\cite{yuksekgonul2023posthoc}: Concept activation vectors of the 170 Broden concepts provided with that method were learned in the 1024-dimensional embedding of GoogLeNet with linear support vector machines, and~a sparse linear classifier over the standardized concept scores was trained with an elastic-net penalty. The~hybrid variant adds a residual linear classifier on the embedding and was trained with three random seeds (0, 1, and~2), over~which the standard deviation of its accuracy was at most 0.73 percentage points on the 13 classes and 0.03 on the other classes. The~regularization strength and the learning rate of the residual classifier were chosen on 50 training images per class that were held out for this~purpose.

\subsubsection{Continual Learning~Baselines}
\label{sec:cl}
For Learning without Forgetting (LwF) \cite{li2018learning} and Elastic Weight Consolidation \mbox{(EWC) \cite{kirkpatrick2017overcoming}} in Section~\ref{sec:res-imagenet}, we trained the original GoogLeNet on the 16,900 training images of the 13 mammal classes for 100 epochs with SGD, an~initial learning rate of 0.0001 that is multiplied by 0.1 every 30 epochs, and~a batch size of 64. LwF adds a distillation term on the outputs of the original network for the other 987 classes, with~a temperature of 2, and~EWC adds a quadratic penalty on the change of each weight, weighted by its Fisher information. The~weight of this term was chosen on held-out training images, among~1, 3, and~10 for LwF and among 0.01, 0.1, and~1 for EWC, which gave 10 and 1. Each method was trained with three random seeds (0, 1, and~2), over~which the standard deviation of its accuracy was at most 0.24 percentage points on the 13 classes and 0.06 on the other~classes.

\subsubsection{Compute~Resources}
We use 2 RTX-2080 GPUs and 2 Tesla V100 GPUs%
{} (NVIDIA, Santa Clara, CA, USA). We run knowledge distillation on an RTX-2080, which takes about 2~h for 100 epochs, and~we train the GRN on a Tesla V100, which takes 1~h for 100~epochs.

\section{Results}
\unskip

\subsection{Experimental Results on Six Image Classification~Tasks}
\label{sec:res-six}
We first evaluate the performance of HNI on six different tasks: Cats classification~\cite{6248092}, Cars classification~\cite{6755945}, Monkeys classification~\cite{renard2018monkey}, Flowers classification~\cite{saxena2022flower}, Fashion products classification~\cite{kawar2020apparel} and Buildings classification~\cite{Philbin07}. All six datasets were downloaded from Kaggle; where a Kaggle distribution derives from a published benchmark, we cite the original benchmark and give the Kaggle link in the reference list. The~numbers of images and classes actually used in each task are listed in Table~\ref{tab:6exp}. For~Cats, we used the 12~cat breeds of the Oxford-IIIT Pet dataset. For~Cars, we merged the 196 make--model--year labels of Stanford Cars into 10 body-type classes (sedan, SUV, convertible, coupe, cab, hatchback, wagon, van, minivan, and~a residual class for models whose name carries no body-type keyword). For~Buildings, we used the 5,063 images of the Oxford Buildings collection, labeled by the 17 landmark or search-term prefixes of their file names (the 11 annotated landmarks plus six additional search terms, including a generic ``Oxford'' class). Monkeys and Flowers were used with the class structure of their Kaggle distributions. For~Fashion products, we used the Kaggle Apparel Dataset, whose images are labeled by color and garment type; we used the eight garment-type labels (dress, pants, shirt, shoes, shorts, suit, hoodie, and skirt) as classes and did not use the color attribute. For~all six tasks, the~original network is a ResNet-18~\cite{he2016deep} pretrained on ImageNet and fine-tuned on the respective dataset. For~each dataset, 80\% of the images were used for training and 20\% for testing; for Cats, the~split was 70\% and 30\%. Training images were randomly cropped to the input size and flipped horizontally, and~test images were resized and center-cropped. We could then inspect the confusion matrix and find the most confused classes as the classes of interest for which we could modify the logic. As~in the ImageNet experiment below, this confusion matrix was computed on the training images, so the choice of the classes of interest did not depend on the test set; all accuracies in Table~\ref{tab:6exp} are measured on held-out test images. The~network-to-human path showed the reasoning logic for those classes of interest with structural concept graphs. Then, humans made modifications to the classes of interest, and the human-to-network path transferred the human reasoning logic back to the original~model.

Specifically, in~each dataset, an~inspection of the confusion matrix after the initial network training revealed the most confused classes (e.g., for~Cars classification, it was convertible vs. coupe; for Buildings, it was Cornmarket, Hertford, and~the generic Oxford class; for Flowers classification, it was Orchid, Lily, and~Iris). We then asked humans to edit the corresponding c-SCGs: substitute a visual concept in each graph with another promising concept from the concept pool, or~modify the structural relationship between concepts. It is important to note that humans only need to edit one graph per class, and~the modifications will automatically propagate to every instance image when the modified logic is transferred back to the original network via the human-to-network path. Humans do not need to modify each image in the dataset individually. For~example, for~Cars, humans only modified two graphs with four nodes each: one for the convertible class and one for~the coupe class.

Table~\ref{tab:6exp} shows the performance before and after humans modified the reasoning logic through HNI to improve the original network's performance. Human modification improved classification accuracy for all modified classes (+3.34\% to +10\%). In~addition, this process did not decrease the overall accuracy of the network on all classes. Overall, with~only a few minutes of human work per class to inspect and possibly correct one c-SCG, an~improved network was created that is a direct drop-in replacement for the original network (both networks have the same structure).

\begin{table}[H]
\caption{Humans improve a network's performance with HNI: experiments on six different image classification tasks (performance is tabulated as percent correct classification).\label{tab:6exp}}
\begin{adjustwidth}{-\extralength}{0cm}
\setlength{\tabcolsep}{3.5mm}
\begin{tabularx}{\fulllength}{cccccc}
\toprule
\textbf{Datasets} & \textbf{\# Images} & \textbf{Classes} & \textbf{\# Classes} & \textbf{Original Performance} & \textbf{Performance with HNI} \\
\midrule
\multirow[m]{2}{*}{Cats}      & \multirow[m]{2}{*}{2382}  & modified classes & 2  & 88.33 & 91.67 \textcolor{red}{(+3.34)%
} \\
                              &                           & all classes      & 12 & 93.06 & 93.61 \textcolor{red}{(+0.55)} \\
\midrule
\multirow[m]{2}{*}{Cars}      & \multirow[m]{2}{*}{16185}  & modified classes & 2  & 83.33 & 91.67 \textcolor{red}{(+8.34)} \\
                              &                           & all classes      & 10 & 86.33 & 88.33 \textcolor{red}{(+2.00)} \\
\midrule
\multirow[m]{2}{*}{Monkeys}   & \multirow[m]{2}{*}{1369}  & modified classes & 3  & 78.75 & 85.00 \textcolor{red}{(+6.25)} \\
                              &                           & all classes      & 10 & 90.07 & 93.75 \textcolor{red}{(+3.68)} \\
\midrule
\multirow[m]{2}{*}{Flowers}   & \multirow[m]{2}{*}{22267} & modified classes & 3  & 78.94 & 85.76 \textcolor{red}{(+6.82)} \\
                              &                           & all classes      & 10 & 82.37 & 85.57 \textcolor{red}{(+3.20)} \\
\midrule
\multirow[m]{2}{*}{Fashion}   & \multirow[m]{2}{*}{16170} & modified classes & 3  & 61.71 & 67.14 \textcolor{red}{(+5.43)} \\
                              &                           & all classes      & 8  & 73.79 & 74.37 \textcolor{red}{(+0.58)} \\
\midrule
\multirow[m]{2}{*}{Buildings} & \multirow[m]{2}{*}{5063}  & modified classes & 3  & 47.78 & 57.78 \textcolor{red}{(+10.00)} \\
                              &                           & all classes      & 17 & 53.73 & 54.51 \textcolor{red}{(+0.78)} \\
\bottomrule
\end{tabularx}
\noindent{\footnotesize{The values in red are the changes relative to the original network, in percentage points.}}
\end{adjustwidth}
\end{table}
\unskip

\subsection{Experimental Results on ImageNet Classification~Tasks}
\label{sec:res-imagenet}
We then evaluate the performance of an ImageNet-pretrained GoogLeNet classifier~\cite{szegedy2015going} on the validation dataset of ImageNet. Figure~\ref{fig:4}a shows the confusion matrix, computed on the ImageNet training set. The~training set is used to select the super-classes to modify, whereas all accuracies reported below are measured on the validation set. For~visualization, we re-order the class sequence based on the class hierarchy proposed in~\cite{bilal2017convolutional}. Specifically, the~classes in the same red squares belong to the same super-class, such as vehicles, mammals, or birds. We use two experiments (the local logic of mammals and vehicles) to show how humans can improve the performance of the network by modifying the reasoning logic. Most of the time, we do not need to modify the reasoning logic of all classes, but~only of classes of interest, which form a local logic. For~instance, as~different classes of mammals are easily confused, we asked human users to help improve the mammal classification performance (local logic) with our framework (Figure~\ref{fig:4}(b2) shows the confusion matrix of 13 mammal classes). The~goal is to improve the performance of classes of interest (13 classes of mammals), while avoiding performance degradation of other classes (Table~\ref{tab:mammal_exp}). We first use the network-to-human path of HNI to visualize the reasoning logic of the original network. A~human user can modify the concepts in question. Table~\ref{tab:mammal_exp} reports the classification accuracy of the original network, of~a hard-label fine-tuning baseline (Section~\ref{sec:append_dis}), and~of the network refined with HNI, for~the 13 mammal classes that were modified, for~the other 987 classes, and~for all 1000 ImageNet classes. In~this first large-scale experiment, we engaged experts with a background in machine learning to modify the reasoning logic.
We then trained the GRN with the updated c-SCG (details in Section~\ref{sec:h2n}). To~transfer human logic back to the original network, we use partial knowledge distillation (Section~\ref{sec:h2n}).
With HNI, the~accuracy on the 13 mammal classes improved by 2.00 percentage points (from 76.31\% to 78.31\%), and~the accuracy on the other 987 classes did not decrease (from 69.68\% to 69.77\%), so that the overall accuracy also increased slightly. The~hard-label fine-tuning baseline reached a slightly higher accuracy on the mammal classes, but~its accuracy on the other 987 classes dropped sharply, and~its overall accuracy fell well below that of the original network. Thus, fine-tuning on hard labels traded a small gain on the classes of interest for a large loss on the remaining classes, whereas HNI improved accuracy on the classes of interest without reducing accuracy on the remaining ones. Two continual-learning methods, Learning without Forgetting (LwF) \cite{li2018learning}, which is itself a distillation method, and~Elastic Weight Consolidation (EWC) \cite{kirkpatrick2017overcoming}, showed the same pattern (Table~\ref{tab:mammal_exp}; implementation details in Section~\ref{sec:cl}): Both raised the accuracy on the 13 classes more than HNI did, and~both lowered the accuracy on the other 987 classes. The~experimental results show that humans can accurately modify the reasoning logic of the class of interest to improve the performance of the original~network.

\begin{table}[H]
\caption{Humans can improve a network's performance with HNI. We conduct large-scale experiments on the ImageNet dataset, which contains 1000 real-world classes. We show results of one of the large-scale experiments, for~the super-class of mammals (13 classes), to~show how one can use HNI to improve performance within a super-class without degrading performance of other classes. The~fine-tuning baselines are trained on hard labels only ($\alpha = 0$, $\beta = 1$ in Equation~(\ref{Eq.1})); training details are given in Section~\ref{sec:append_dis}. LwF and EWC are continual-learning methods trained on the images of the 13 mammal classes (Section~\ref{sec:cl}). PCBM is a post hoc concept bottleneck model~\cite{yuksekgonul2023posthoc} built on the same network, and PCBM-h is its hybrid variant, each shown before and after concept weights of the 13 mammal classes are pruned; the LwF, EWC, and~PCBM-h rows are means over three seeds. Accuracy (\%) on the ImageNet validation set.
\label{tab:mammal_exp}}
\begin{tabularx}{\textwidth}{lCCC}
\toprule
\textbf{Method} & \textbf{13 Modified Classes} & \textbf{987 Other Classes} & \textbf{All 1000 Classes} \\
\midrule
Original network                   & 76.31 & 69.68 & 69.77 \\
Fine-tuning, hard labels only      & 78.62 & 64.14 & 64.32 \\
LwF                                & 79.95 & 66.60 & 66.78 \\
EWC                                & 80.26 & 62.91 & 63.13 \\
\midrule
PCBM, no edit                      & 75.54 & 67.27 & 67.38 \\
PCBM, pruning by simulated user    & 62.62 & 67.29 & 67.23 \\
PCBM, pruning, best case           & 73.69 & 67.28 & 67.36 \\
PCBM-h, no edit                    & 76.41 & 69.42 & 69.51 \\
PCBM-h, pruning by simulated user  & 71.03 & 69.44 & 69.46 \\
PCBM-h, pruning, best case         & 76.36 & 69.42 & 69.51 \\
\midrule
HNI                                & 78.31 \textcolor{red}{(+2.00) %
} & 69.77 \textcolor{red}{(+0.09)} & 69.88 \textcolor{red}{(+0.11)} \\
\bottomrule
\end{tabularx}
\noindent{\footnotesize{The values in red are the changes relative to the original network, in percentage points.}}
\end{table}

We also compared HNI with a post hoc concept bottleneck model (PCBM) \cite{yuksekgonul2023posthoc} built on the same GoogLeNet (Table~\ref{tab:mammal_exp}; implementation details in Section~\ref{sec:pcbm}). Without~any edit, its hybrid variant is close to the original network in accuracy, and~its purely concept-based variant is about two points below it. To~simulate a human intervention, we pruned, for~each of the 13 mammal classes, up~to four of its highest-weighted concepts that describe neither a part of the animal nor its coat. This pruning lowered the accuracy on the 13 classes, and~so did the other pruning rules that we tried, including rescaling the remaining weights after pruning. Even when the pruned weights were chosen to maximize the accuracy on held-out training images, the~accuracy on the 13 classes did not exceed that of the unedited model. In~this experiment, pruning concept weights therefore did not correct the confusions among the 13 classes, whereas HNI raised their accuracy by 2.00 percentage~points.

As Figure~\ref{fig:4}a shows, most errors of the original network are confusions within a super-class, so the correction concerns how the network chooses among the 13 classes. The~soft label of HNI changes only this choice: The original network sets the total probability of the 13 classes, and~the GRN, trained on the human-modified c-SCGs, divides it among them. Fine-tuning, LwF, and~EWC in Table~\ref{tab:mammal_exp} have only hard labels for the 13 classes, and~these classes hold half or all of their training images. This likely shifts the predictions toward the 13 classes, so their gain on these classes comes with a loss on the others. LwF loses less than EWC, which is consistent with its distillation term on the outputs of the other classes. PCBM does not retrain the network, and~its concepts come from an external concept bank, so pruning can only remove evidence for a class and cannot add what separates it from a similar class. In~HNI, the~concepts are found in images of the class itself, and~a human user can replace a concept with a more discriminative one. HNI is therefore suited to cases where a few classes need a correction and the rest of the network should stay as it~is.

\begin{figure}[H]
\includegraphics[width=\textwidth]{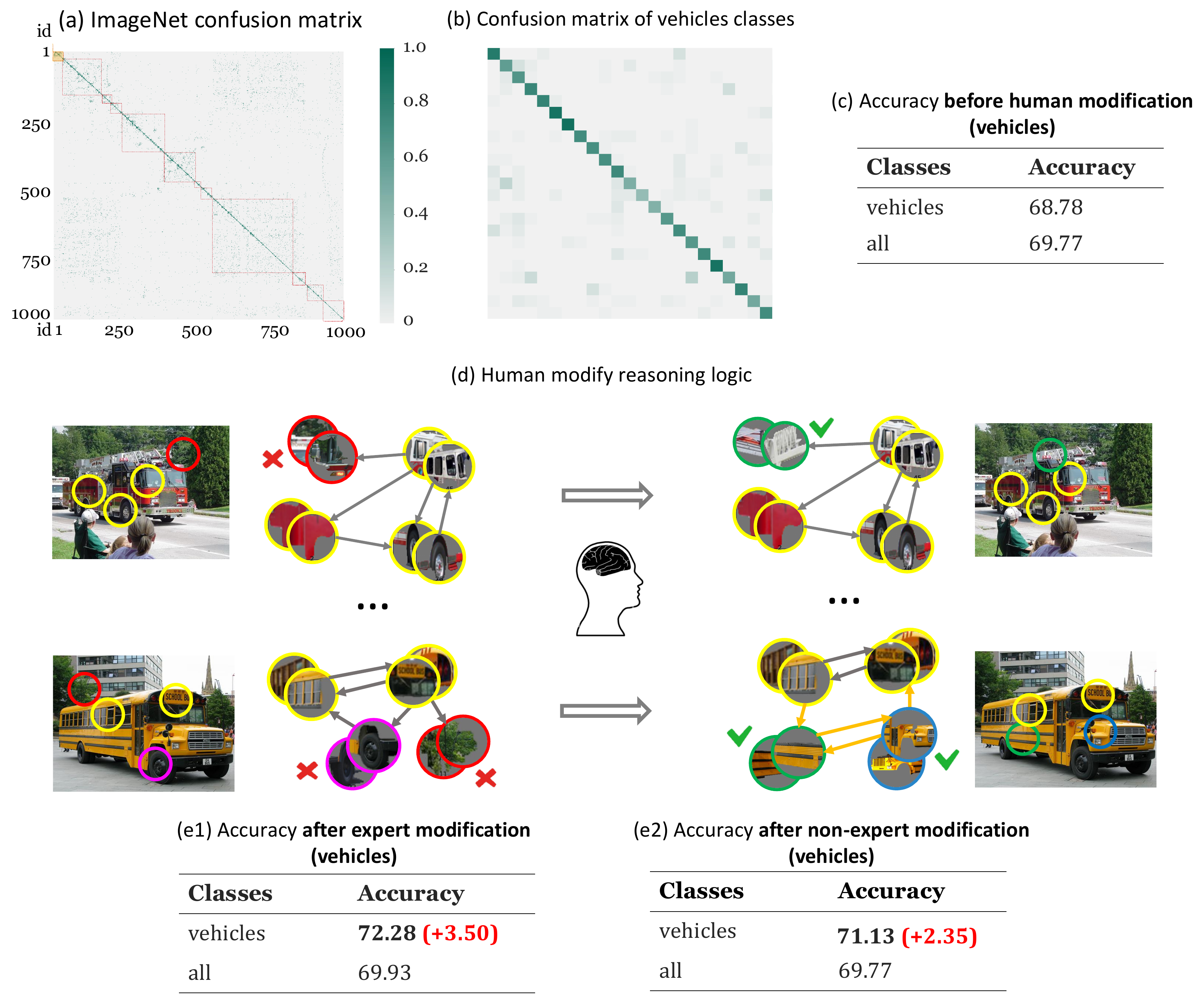}
\caption{Both %
 expert and non-expert opinions can improve a network's performance with HNI.
(\textbf{a}) Confusion matrix of a 1000-class original GoogLeNet image classification network trained on ImageNet.
We consider the super-class of vehicles (\textbf{b}), with~an original accuracy over these classes of 68.78\% (\textbf{c}).
For each class, the~network-to-human pass was used to show the reasoning logic of the original network as a c-SCG to a human operator (\textbf{d}). The~operator spotted and corrected any reasoning errors of the network. The~human-to-network pass then distilled the human-modified logic back to the original network with the help of a graph neural network and partial knowledge distillation. Performance was improved on the vehicle classes without degrading the accuracy on the remaining classes, demonstrating how both experts (\textbf{e1}) and non-experts (\textbf{e2}) could use their own knowledge to correct reasoning errors of the network and improve network accuracy. Red dashed boxes in (\textbf{a}) mark the super-classes. The~cross and check marks and the yellow arrows in (\textbf{d}) are used as in Figure~\ref{fig:4}, and~the red numbers in (\textbf{e1},\textbf{e2}) are the gains over (\textbf{c}).\label{fig:7}}
\end{figure}

We then conducted a similar experiment on the local logic of vehicles. The~test results are shown in Figure~\ref{fig:7}. We asked experts with a background in machine learning to modify the reasoning logic. As~shown in Figure~\ref{fig:7}(e1), expert modification improved the accuracy on the 23 vehicle classes from 68.78\% to 72.28\%, a~gain of 3.50 percentage points, and~the accuracy on all 1000 classes from 69.77\% to 69.93\%. Appendix~\ref{sec:abl} separates the contributions of concept selection and graph edges: The node-only setting reaches 71.57\% on vehicles, while including expert-modified edges adds a further 0.71 percentage points. Random concept selection instead lowers the vehicle accuracy to 62.35\%. To~gauge whether human expertise in machine learning was important to our process, we then asked 22~human participants without any particular background in machine learning to modify the reasoning logic (Appendix~\ref{sec:human}). We designed a web interface that participants used to visualize and modify the network's reasoning logic, and~aggregated the 22 responses into one c-SCG per class by majority vote over the selected concepts (Appendix~\ref{sec:human}). For~the 23~vehicle classes, the~participants replaced 0.8 of the four nodes and deleted 1.4 edges per class on average. The~median time to complete the questionnaire was 56~min, about 2.4~min per class. As~shown in Figure~\ref{fig:7}(e2), we see a similar improvement for the classes of interest (vehicles).

\subsection{Fidelity of the~c-SCG}
\label{sec:fidelity}
To measure how faithfully a c-SCG reflects the original network, we ran a masking test on the vehicle experiment of Section~\ref{sec:res-imagenet}. For~1147 ImageNet validation images of the 23 vehicle classes, we matched the four concepts of the c-SCG of the true class to the image as in Section~\ref{sec:n2h}, replaced the matched regions with gray, and~recorded the probability that the original GoogLeNet assigned to the true class. For~comparison, we masked the same area of the pixels ranked highest by Grad-CAM~\cite{selvaraju2017grad}, and, as~controls, randomly chosen grid cells and randomly chosen Semantic SAM segments of about the same area. We also ran the reverse test, in~which only the selected regions were kept and the rest of the image was replaced with~gray.

Table~\ref{tab:fidelity} shows the results. Masking the c-SCG regions removed most of the network's confidence in the true class, more than masking random regions of the same area and about as much as masking the Grad-CAM regions. When only the c-SCG regions were kept, the~network retained more of its confidence than with the Grad-CAM regions or the random regions. The~drop after masking, the~differences from the random regions, and~the difference from Grad-CAM in the reverse test were significant (paired Wilcoxon signed-rank tests, $p < 0.001$). We also computed the TCAV score~\cite{kim2018interpretability} of every concept of the 23 c-SCGs. For~92\% of the 92 concepts, the~score was above 0.5. That is, the~concept raises the output of the network for its class. Overall, the~regions named by a c-SCG are as important to the original network as those found by a gradient-based attribution method, which supports using the c-SCG to describe what the network relies~on.

 \vspace{-6pt}
\begin{table}[H]
\caption{Fidelity of the c-SCG on 1147 ImageNet validation images of the 23 vehicle classes: mean probability that the original network assigns to the true class, and~its top-1 accuracy (\%), when a region is masked and when only that region is kept. The~Grad-CAM and random regions cover about the same area as the c-SCG regions.
\label{tab:fidelity}}
\begin{tabularx}{\textwidth}{lCCCC}
\toprule
 & \multicolumn{2}{c}{\textbf{Region Masked}} & \multicolumn{2}{c}{\textbf{Only Region Kept}} \\
\textbf{Region} & \textbf{Probability} & \textbf{Accuracy} & \textbf{Probability} & \textbf{Accuracy} \\
\midrule
None (original image)  & 0.54 & 68.9 & --   & --   \\
Random grid cells      & 0.10 & 18.6 & 0.07 & 12.7 \\
Random segments        & 0.30 & 48.8 & 0.19 & 30.5 \\
Grad-CAM               & 0.05 & 7.8  & 0.38 & 53.8 \\
c-SCG concepts         & 0.06 & 9.5  & 0.43 & 58.6 \\
\bottomrule
\end{tabularx}
\end{table}
\unskip

\subsection{Compositional Zero-Shot Learning: Humans Teach the Network to Learn New Objects Through~HNI}
\label{sec:2.3}
We explore a possible application to zero-shot learning on a small example dataset by using the proposed Human--Network Interface (HNI). The~high-level idea is that understanding a new object can be represented as a new class-specific c-SCG, consisting of visual concepts (nodes) and concept relationships (edges). Our HNI allows humans to design new c-SCGs for new object categories, using existing primitive visual concepts (nodes) or relationships (edges) discovered from other classes. The~new c-SCGs can then be distilled back to the original network, thereby guiding the original network to encode new object categories (i.e., zero-shot learning).
While learning to recognize new classes, the~original network will not ``forget'' the old classes. In~our experiment, the~network first learned eight objects A, B, C, D, E, F, G and H using backpropagation and 300 training images and 216 test images.
Then, new objects I, J, and K were designed by the authors as new combinations of the parts used in A--H and have only 216 test images each; the authors wrote their c-SCGs directly from this part composition without~inspecting any rendered image of the new objects, and~no image of I, J, or~K was used at any stage before testing. This setting differs from conventional zero-shot learning in how a new class is described and in how the network acquires it. Conventional methods describe each unseen class with attribute or semantic annotations and recognize it through a mapping learned on the seen classes~\cite{xian2018zero}, whereas here a human composes the c-SCG of the new class from visual concepts that the network discovered on the seen classes, and~this c-SCG is then distilled into the network. Because~I, J, and~K are by design new combinations of the parts used in A--H, the~pilot is closest to compositional zero-shot learning~\cite{huynh2020compositional} and does not cover classes whose parts the network has never seen (see Section~\ref{sec:discussion}). Figure~\ref{fig:zero-shot} shows the detailed workflow:

\begin{figure}[H]
\begin{adjustwidth}{-\extralength}{0cm}
\centering
\includegraphics[width=\fulllength]{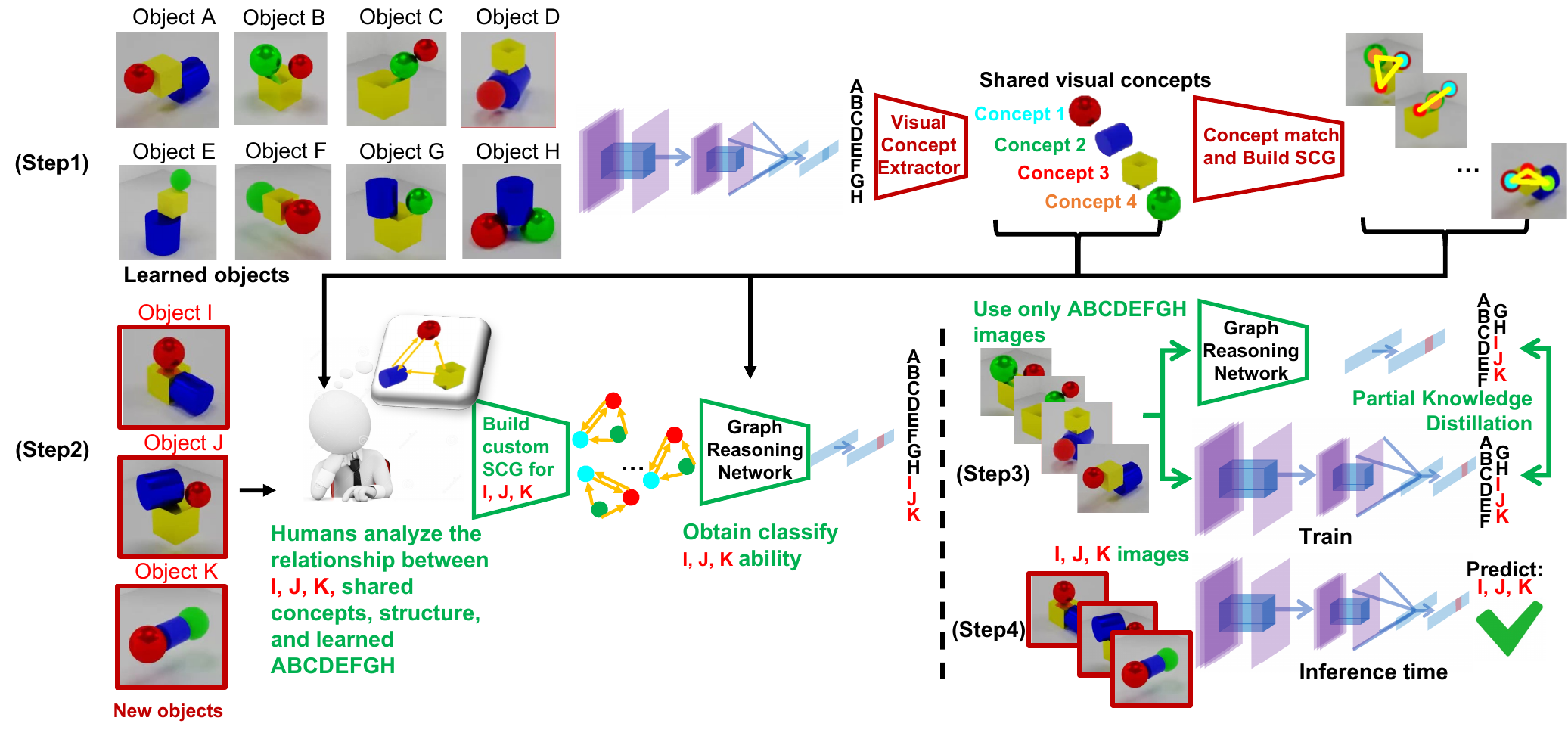}

\vspace{6pt}
{\footnotesize
\begin{tabular}{l|ccccccccccc}
\toprule
Category & A & B & C & D & E & F & G & H & \textbf{I} & \textbf{J} & \textbf{K} \\
\midrule
Original NN & 0.8 & 0.79 & 0.9 & 0.74 & 0.87 & 0.78 & 0.9 & 0.9 & 0 & 0 & 0 \\
Modified NN & 0.78 & 0.78 & 0.86 & 0.72 & 0.85 & 0.8 & 0.87 & 0.89 & \textbf{0.78} & \textbf{0.9} & \textbf{0.76} \\
\bottomrule
\end{tabular}}
\end{adjustwidth}
\caption{Compositional %
 zero-shot learning pilot study: Human users teach the network to learn to encode new objects with HNI. Section~\ref{sec:2.3} provides an explanation of each step. Bottom results show the performance of zero-shot learning with HNI. The~original ResNet-18 network (pretrained on ImageNet) trained with images of objects A--H cannot identify new objects I, J, and K in the test set. Humans can teach the ResNet-18 to encode and recognize new objects I, J, and K with~HNI. Red marks the new objects I, J, and K, and~green marks the parts of the pipeline in which the human knowledge is used. The bold numbers in the table are the accuracies of the new objects after the modification.\label{fig:zero-shot}}
\end{figure}

Step 1: Network-to-human:%
{}
We train a classifier for eight objects A to H (Figure~\ref{fig:zero-shot}, Step 1). We use VCE to discover the visual concepts and find the shared concepts. We match the shared visual concepts from training images and form image-level SCGs (I-SCGs) for all training images of objects A to~H.

Step 2: Human-to-network: Building new c-SCGs for new objects I, J, and K and training a new GRN (Figure~\ref{fig:zero-shot}, Step 2).
It is straightforward for humans to learn about a new class as they can relate the patterns and components of the new class to those they have seen in the past. We try to implement a similar mechanism here in describing the new class to the GRN using a c-SCG. We construct novel I-SCG training instances with visual concepts and relationships from learned classes, in~an automated fashion.
For~instance, to~form an I-SCG for new object I, we use its design to determine which of its parts are shared with objects A to H. Hence, we randomly sample one I-SCG from object A and use its concept 1 as the node of concept 1 in I's I-SCG. Similarly, we obtain I's nodes of concepts 2 and 3 by randomly sampling I-SCGs of objects E and G. To~construct I-SCG edges for object I, we sample I-SCGs of D and form the edges of I based on their similar structures. Building I-SCGs for new objects J and K is similar. We form a new I-SCG training set by adding the novel I-SCGs of I, J, and K to the original training set and then train a GRN that can classify objects A to H and I, J, and K.

Step 3: Transfer knowledge from GRN back to the original network (Figure~\ref{fig:zero-shot}, Step 3). We use knowledge distillation to transfer the knowledge about new objects I, J, and K from GRN back to the original network. Before~distillation, the~output layer of the student network is extended from 8 to 11 units by appending one randomly initialized row per new class; all other weights are inherited from the original network. In~this process, we \textit{only} use the images of A to H as the training set, and~only use the soft label from GRN without any hard label to avoid bias toward old~classes.

Step 4: Network learns the knowledge to encode new objects without forgetting the knowledge about old classes (Figure~\ref{fig:zero-shot}, Step 4). The bottom result in Figure~\ref{fig:zero-shot} shows the performance of zero-shot learning with our HNI. The~original network, trained on A--H only, recognizes none of the new objects (0\% on I, J, and~K), whereas the refined network recognizes them with 78\%, 90\%, and~76\% accuracy, with~only small changes on A--H. Since no image of I, J, or~K was used at any stage, this ability can only have come from the human-composed c-SCGs: Neither additional training on the A--H images nor the distillation procedure by itself carries any information about the new objects. The~pilot therefore shows directly that the content of a c-SCG is transferred into the network. The~OBJECT dataset used in this experiment is described in detail in Appendix~\ref{sec:object}.

We also ran the same pipeline on real fine-grained images of the~bird species in CUB-200-2011~\cite{wah2011caltech}, with~the split of~\cite{xian2018zero} into 150 seen and 50 unseen species. Here, the composition of each unseen species was not written by a person but derived by a fixed rule from the attribute table of the dataset: The c-SCG of an unseen species is composed of concepts of its parts, such as the head with its beak, crown, and~throat, the~body, the~wings, and~the legs, each borrowed from a seen species that is similar to it in the attributes of that part. For~example, the~yellow-headed blackbird takes its head from the prairie warbler, which is largely yellow, and~its body and legs from two black birds, the~common raven and the American crow. Without~HNI, the~original ResNet-18, trained on the seen species only, recognizes the unseen species with 1.9\% accuracy, which is chance level for 50 classes. After~HNI, it recognizes them with 41.7\% accuracy when the choice is among the 50 unseen species, and~its accuracy on the seen species drops by 1.6 percentage points. With~random compositions, the~accuracy is 0.6\%. The~settings of this experiment, given in Section~\ref{sec:append_dis}, were chosen on a development split in which 50 of the seen species were held out as new classes. The~influence of the parameters of partial knowledge distillation on this experiment is analyzed in Appendix~\ref{sec:sens}.

\subsection{More Edge (Concept Relationship) Modification~Experiments}
\label{sec:edges}
\begin{figure}[H]
\includegraphics[width=\textwidth]{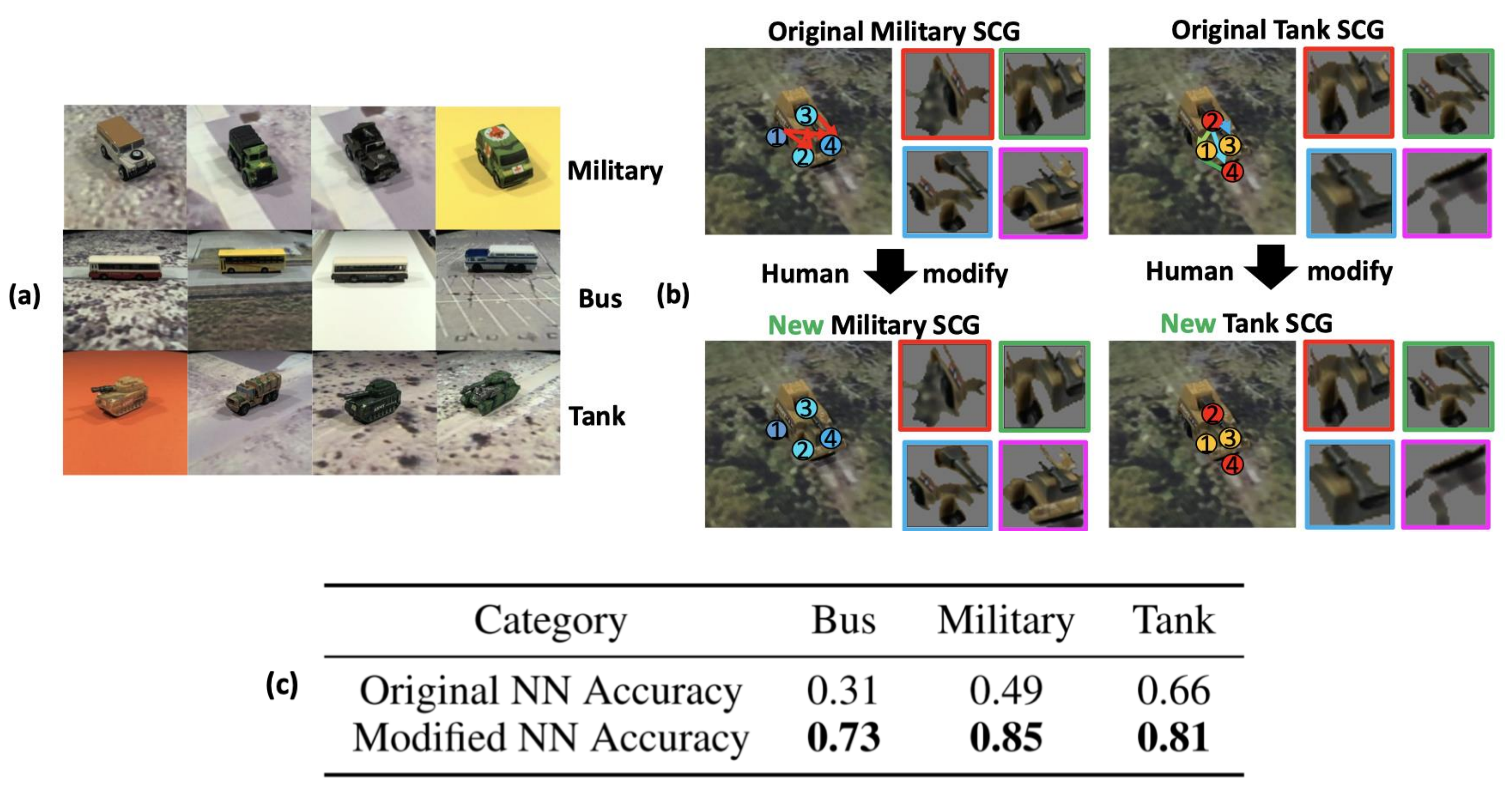}
\caption{Example %
 of edge (concept relationship) modification. (\textbf{a}) Biased iLab dataset.
(\textbf{b}) A human user can remove incorrect edges to guide the model to ignore irrelevant concept relationships introduced by dataset bias. (\textbf{c}) iLab-20M three-class classifier performance. In~(\textbf{b}), the~numbered circles are the nodes of the SCG, the~four framed patches show the concepts of these nodes, and~the arrows between the nodes are the edges, which the human removes in the new SCG. The~bold numbers in (\textbf{c}) are the accuracies after the modification.\label{fig:edge}}
\end{figure}

To test whether human input could alleviate network bias inherited from a biased training dataset, we conduct an edge (concept relationship) modification experiment on the iLab-20M~\cite{borji2016ilab} dataset, in which we can control vehicle poses to introduce bias into concept relationships.
iLab-20M contains images of toy vehicles placed on a turntable and photographed using 11~cameras at different viewpoints. We tailor a subset of iLab-20M to train a three-class vehicle classifier with ResNet-18: bus, military, and~tank. In~the training set, each class has 400~images. We manually introduce biases in the pose of each class: All buses are shown in pose 1, all military vehicles in pose 2, and all tanks in pose 3 (Figure~\ref{fig:edge}a). We construct an unbiased test set where each kind of vehicle has all three~poses.

After training, we use the network-to-human path to reveal the reasoning logic of the original network to humans by visualizing the c-SCG and
explaining the reasoning logic on misclassified images using I-SCGs.
Human users found that important concepts in the c-SCG are mostly in the foreground and are consistent with the users' own understanding of the class of interest.
Explanations for incorrect predictions likewise show that most of the detected visual concepts made a positive contribution to the correct class. Thus, no node modification was needed. However, the~structural relationship between concepts contributed mostly negatively, which caused incorrect predictions (Figure~\ref{fig:edge}b) (we use a positive/negative contribution analysis similar to that of~\cite{ge2021peek}). To~eliminate the unstable/independent concept relationship, human users delete all edges in the c-SCG and train a GRN with the new c-SCG. The~new GRN focuses only on visual concepts during decision-making, while it does not pay attention to the relationship between them. Although, in~general, deleting all edges may be too extreme, in~this case, it is one reasonable way to correct the problem as most errors come from pose bias in the training set, and~edge features in I-SCGs rely heavily on the pose of target objects in this case.
After the modification, we use partial knowledge distillation to modify the decision logic of the network. On~the unbiased test set, the~accuracy of the modified network rises from 0.31 to 0.73 for buses, from~0.49 to 0.85 for military vehicles, and~from 0.66 to 0.81 for tanks (Figure~\ref{fig:edge}c). This experiment is informative beyond the size of the gain. The~training set is pose-biased and the test set is not, so the improvement is measured outside the training distribution. Further training on the same biased images would not be expected to remove a bias that those images themselves carry; the gain is therefore attributable to the change in reasoning logic that the human specified through the c-SCG, namely ignoring the pose-dependent concept relationships, and~that partial knowledge distillation transferred back into the network (the GRN trained without edges is pose-invariant by construction). We regard this as the most direct evidence in this paper that the edited logic, and~not only additional optimization, reaches the original network, while noting that a same-budget fine-tuning control on the biased training set would make the argument fully rigorous.
In other applications, humans may modify nodes and edges simultaneously to improve the performance of the network. To~evaluate user feedback on HNI, we conducted a human user study (Appendix~\ref{sec:human}) with responses from 22~students.

\unskip

\section{Discussion}
\label{sec:discussion}
We showed that HNI addresses three key challenges in knowledge exchange between humans and neural networks. The~first is how to communicate. We propose using Structural Concept Graphs (SCGs) to represent the network's reasoning logic in a format that is understandable by humans. The~network-to-human path employs SCGs to offer local and global explanations of the network's reasoning logic, making it accessible and clear to human users. Class-specific Structural Concept Graphs (c-SCGs) elucidate the network's understanding of each class by highlighting the critical visual concepts employed during decision-making and the relationships between them (global explanation). The~local explanation (image-wise) addresses ``Why'' and ``Why not'' questions, revealing the network's reasoning logic behind its~decisions.

The second challenge is how humans can share their knowledge with the network. Unlike traditional interaction methods where humans participate in the network's training process by gathering new data and retraining the network, our human-to-network path enables humans to directly modify the c-SCG with their knowledge, thereby altering the network's reasoning logic. In~our experiments, using a Graph Reasoning Network and partial knowledge distillation, humans could improve the performance of the original network for a local logic of interest, without~degrading performance on the unmodified classes. The~vehicle ablation (Appendix~\ref{sec:abl}) shows that the choice of concepts matters and that including expert-modified edges provides an additional gain over the node-only setting. Two further experiments provide evidence that the specified logic is transferred to the network: the pose-bias experiment of Section~\ref{sec:edges}, in~which the training set is biased and the test set is not, and~the zero-shot pilot of Section~\ref{sec:2.3}, in~which the network acquires classes of which it has seen no image at all. These experiments test corrections to pose-dependent relationships and recognition of classes absent from the training images, respectively; they complement the vehicle ablation and the hard-label fine-tuning comparison in Table~\ref{tab:mammal_exp}. Notably, human modification of c-SCGs was efficient, because~one only needs to inspect one graph with a few nodes and edges for each class, which takes a human user only a few minutes per class. However, this effort grows with the number of classes that need editing. When the same error is shared by many classes, or~when a model has thousands of classes to correct, editing one graph per class becomes inefficient, which limits the use of HNI on large-scale models. In~addition, all experiments in this paper used convolutional networks. HNI only needs patch features, a~Grad-CAM map, and~the output logits of the network, so it is not tied to convolutional architectures in principle, but~we have not tested it on Vision Transformers or hybrid CNN--Transformer models. %

The third challenge is how humans can teach networks new knowledge. For~instance, humans may want to teach networks about novel classes. Compared with traditional zero-shot learning settings~\cite{geng2020recent,fu2018recent,xian2018zero}, which provide attribute descriptions for images (e.g., stripes, a horse-like shape, or a big four-legged animal), our method makes no assumption about the availability of attribute labels. Instead, we rely on the unsupervised mining of primitive concepts from the training dataset, without~requiring attribute or concept labels. By~combining different subsets of these learned primitive concepts and varying the structural relationships between them, we can use GCN to represent novel classes and eventually guide the network to learn to encode them by HNI. While our method has limitations and has only been tested in a simple pilot experiment and on one benchmark of bird species so far, particularly when a new class cannot be easily represented by the learned primitive visual concepts, it promises to offer flexibility in defining new structural or spatial relationships based on learned relationships. A~further limitation of the pilot is that it is constructive by design: The new objects were composed by the authors from known parts, so the part composition needed to write their c-SCGs was available by construction. In~a real application, this composition would have to be inferred by a human from domain knowledge about the new class, which is a harder and noisier task. In~the experiment on CUB-200-2011, this knowledge came from the human-annotated attribute table of the dataset, and~a fixed rule turned it into the compositions; the attributes decided only which learned concepts were combined and were not given to the network. %

\section{Conclusions}
In this paper, we presented the Human--Network Interface (HNI), a~simple graphical framework for bidirectional knowledge exchange between humans and image classification networks. HNI uses class-specific Structural Concept Graphs (c-SCGs) to facilitate the interaction: The network-to-human path exposes the visual concepts and spatial relationships underlying the network's decisions, and~the human-to-network path lets users correct that reasoning logic by editing a single small graph per class, which is then transferred back into the original architecture through a Graph Reasoning Network and partial knowledge distillation. Simple experiments on six image classification datasets and on ImageNet suggest that both expert and non-expert users can improve accuracy on the modified classes without degrading the accuracy on the remaining classes. The~resulting refined network is a drop-in replacement for the original one. We further explored a pilot application to zero-shot learning, in~which humans defined new classes from learned primitive concepts. Finally, we explored how edge modification might remove pose-related biases learned from the training~data.

In practice, HNI could be used when a domain expert needs to correct the errors of an image classifier on a few classes. For~example, when the classifier relies on a background pattern rather than on the object itself, the~c-SCG of the class shows this, and~the expert can replace the concept in the graph. The~change is then transferred to the network by partial knowledge distillation, which starts from the original weights and uses the existing training images, so no new images or labels have to be collected. Future work includes scaling HNI to larger datasets with richer concept~pools.

\vspace{6pt}

\authorcontributions{%
Conceptualization, W.Z., Y.G. and L.I.; methodology, W.Z. and Y.G.; software, W.Z., Y.G., X.W., D.W. and Z.X.; validation, W.Z. and D.W.; formal analysis, W.Z.; investigation, W.Z.; resources, L.I.; data curation, W.Z.; writing---original draft preparation, W.Z. and Y.G.; writing---review and editing, X.W., Z.X., Z.W. and L.I.; visualization, W.Z.; supervision, Z.W. and L.I.; project administration, L.I.; funding acquisition, L.I. All authors have read and agreed to the published version of the manuscript.}

\funding{Research reported in this publication was supported by the National Eye Institute of the National Institutes of Health under Award Number
R61EY037527. The~content is solely the responsibility of the authors and
does not necessarily represent the official views of the National
Institutes of Health. This work was supported by the National Science
Foundation (award 2318101). The~authors affirm that the views expressed
herein are solely their own and~do not represent the views of the
United States government or any agency~thereof.}

\institutionalreview{The study was conducted in accordance with the Declaration of Helsinki and~approved by the Institutional Review Board of the University of Southern California (protocol code UP-24-00523, approved on 14 June 2024).}

\informedconsent{Participant consent was waived due to the exempt determination of the study by the Institutional Review Board of the University of Southern California: The study only asked participants to interact with a web page on their own computers, posed minimal risk, and~did not collect any personal or identifying information, so no signed consent form was required. Instead, all participants were given an information sheet describing the study before taking part, as~recommended by the Institutional Review Board.}

\dataavailability{The original data presented in the study are openly available in ImageNet (ILSVRC2012) \cite{deng2009imagenet}, iLab-20M~\cite{borji2016ilab}, and~the six datasets of Section~\ref{sec:res-six}, which were downloaded from Kaggle (Cats~\cite{6248092}, Cars~\cite{6755945}, Monkeys~\cite{renard2018monkey}, Flowers~\cite{saxena2022flower}, Fashion products~\cite{kawar2020apparel}, and~Buildings~\cite{Philbin07}). The~source code of this work is openly available at \url{https://github.com/ZoeyZheng0/HumanNetworkInterface} (accessed on 30 November 2026). The anonymized responses collected in the user study (Appendix~\ref{sec:human}) are available from the corresponding author upon reasonable request.}%

\acknowledgments{An earlier version of this work was included in the Ph.D. dissertation of Yunhao Ge~\cite{ge}.}

\conflictsofinterest{Author %
 Ziyan Wu was employed by the company United Imaging Intelligence. The~remaining authors declare that the research was conducted in the absence of any commercial or financial relationships that could be construed as a potential conflict of~interest.}

\abbreviations{Abbreviations}{%
The following abbreviations are used in this manuscript:\\

\noindent
\begin{tabular}{@{}ll}
HNI & Human--Network Interface\\
SCG & Structural Concept Graph\\
c-SCG & Class-specific Structural Concept Graph\\
I-SCG & Image-level Structural Concept Graph\\
GRN & Graph Reasoning Network\\
VCE & Visual Concept Extractor\\
GNN & Graph Neural Network\\
GCN & Graph Convolutional Network\\
CNN & Convolutional Neural Network\\
ML & Machine Learning\\
HILML & Human-in-the-Loop Machine Learning\\
IML & Interactive Machine Learning\\
XAI & Explainable Artificial Intelligence\\
LLM & Large Language Model\\
MLP & Multi-Layer Perceptron\\
BN & Batch Normalization\\
FC & Fully Connected Layer\\
SGD & Stochastic Gradient Descent
\end{tabular}
}

\appendixtitles{yes} %
\appendixstart
\appendix
\section[\appendixname~\thesection]{Human-in-the-Loop User Study}
\label{sec:human}

We conducted a user study with 22 students. We utilized a web-based interface to display the original reasoning of the network, which included the c-SCG with the top 4 visual concepts, as~well as an additional 21 top-ranked visual concepts. The~study protocol was reviewed and approved by our Institutional Review Board (IRB).

The participants were volunteers who joined the human-in-the-loop user study and were compensated USD 10 for their participation; their age range was 18 to 30 years. Participants who had heard about this study from their friends visited the study's online~survey.

\begin{figure}[H]
\begin{adjustwidth}{-\extralength}{0cm}
\centering
\includegraphics[width=\fulllength]{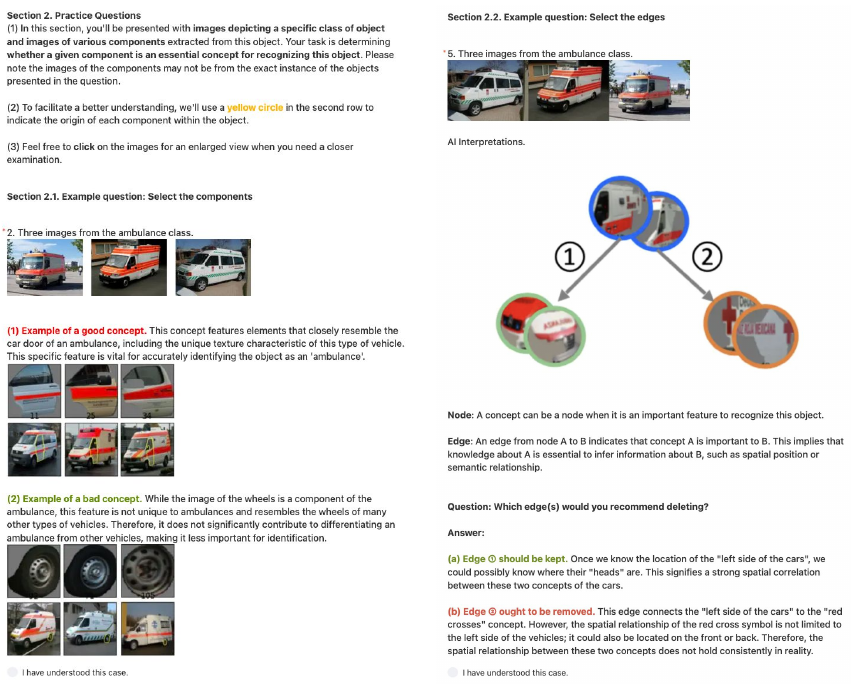}
\end{adjustwidth}
\caption{Practice %
 questions from the questionnaire. The~participants first saw several practice questions that taught them how to choose good concepts and~edges. The~asterisk is the survey platform's mark for a required question.\label{fig:practice}}
\end{figure}

\begin{figure}[H]
\begin{adjustwidth}{-\extralength}{0cm}
\centering
\includegraphics[width=\fulllength]{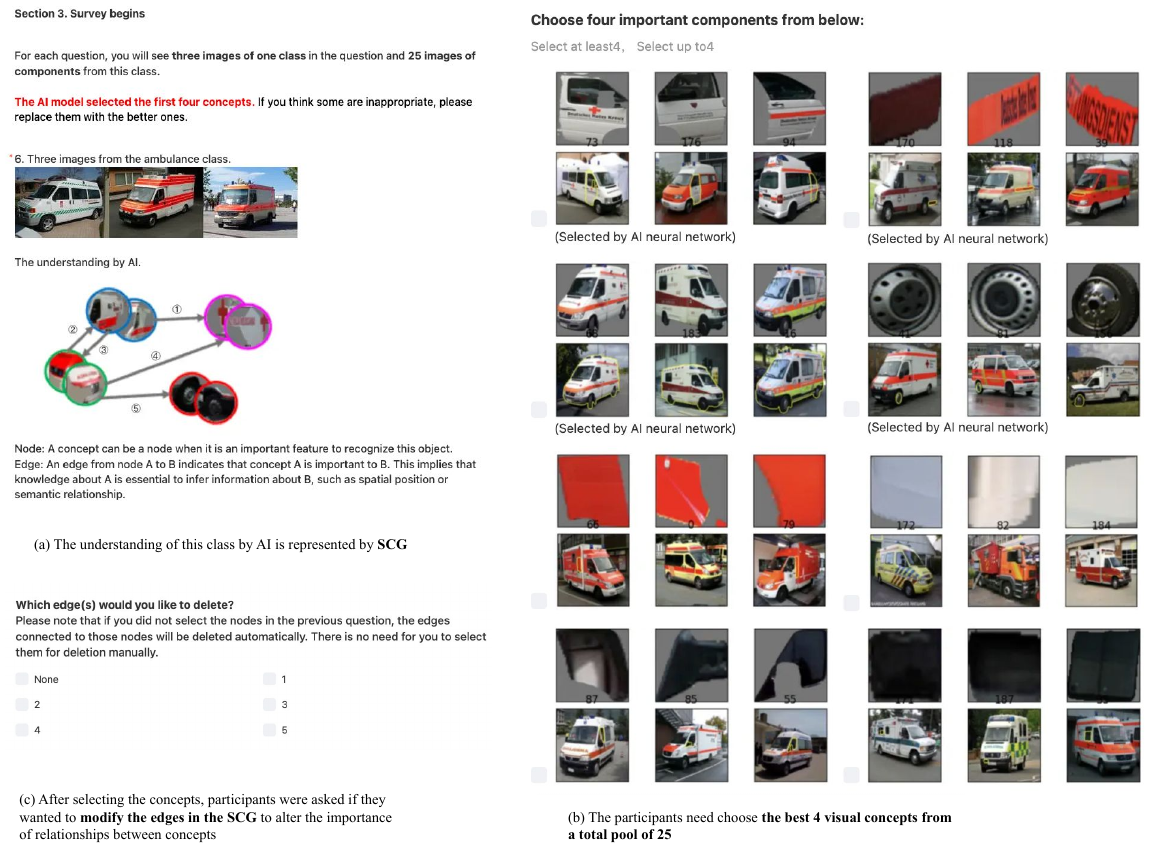}
\end{adjustwidth}
\caption{The %
 experiment proceeded with a series of questions, each asking participants to choose the correct answer for a given class. For~instance, this is a set of example questions for the Ambulance class. The~participants were shown the c-SCG which represents the understanding of this class by the AI model (\textbf{a}). They were then asked to correct the original selection of visual concepts (\textbf{b}) and edges~(\textbf{c}). The~asterisk is the survey platform's mark for a required question.\label{fig:example}}
\end{figure}

Participants first saw several practice questions that taught them how to choose good concepts and edges (Figure~\ref{fig:practice}). They then saw a series of c-SCGs (Figure~\ref{fig:example}a), each of which represents an individual class. For~instance, as~Figure~\ref{fig:example}b shows, participants were first asked to select the best 4 visual concepts from a total pool of 25. They were informed that, in~some cases, the~original 4 concepts chosen by the network might already be the best options, but~in other instances, they might include errors. After~selecting the concepts, participants were shown the edges in the original c-SCG and asked if they wanted to modify them to alter the importance of relationships between concepts, as~illustrated in Figure~\ref{fig:example}c.

The 22 individual responses were aggregated into a single non-expert c-SCG per class by majority vote: For each class, the~four concepts selected most often across participants were taken as the nodes of the non-expert c-SCG. All participants had equal weight, so disagreements were settled by the number of votes, and~when concepts had the same number of votes, the~one with the higher importance score was kept. The~network refined from these aggregated c-SCGs is the one evaluated in Figure~\ref{fig:7}(e2).

The survey platform recorded the time from opening the questionnaire to submitting it; the median was 56~min, and~the interquartile range was 44 to 70~min. Each c-SCG shown to the participants had five edges. For~each edge, 78\% of the participants on average gave the majority answer, to~select the edge for deletion or not (Fleiss' $\kappa$ = 0.23 over the 115 edges of the 23 classes). For~each class, 67\% of the participants on average kept the most common number of the four original concepts (Fleiss' $\kappa$ = 0.25). The~questionnaire did not include a question on user~satisfaction.

\section[\appendixname~\thesection]{More Details of the OBJECT Dataset}
\label{sec:object}
\begin{figure}[H]
\includegraphics[width=\textwidth]{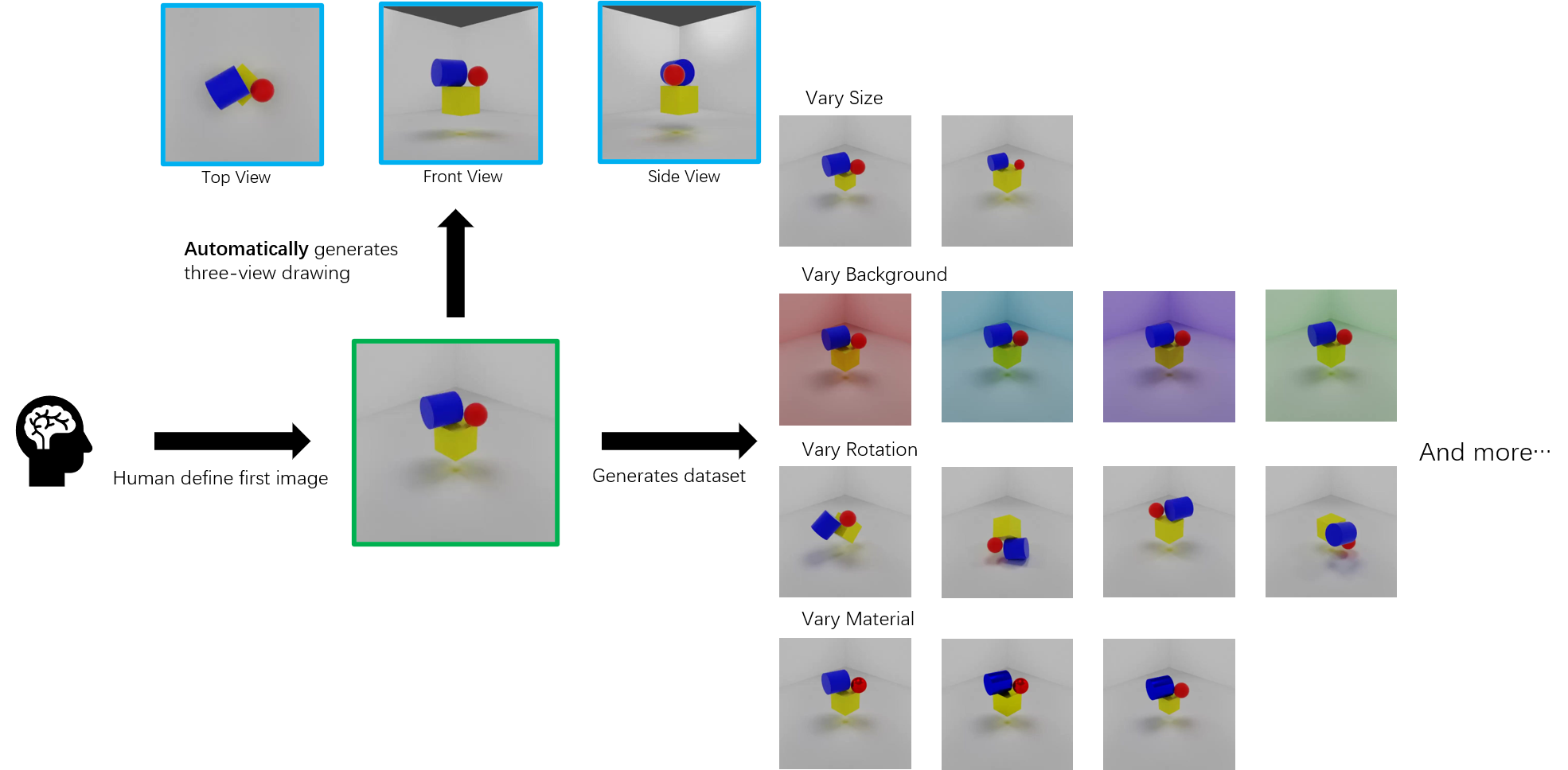}
\caption{Overview %
 of the OBJECT~dataset.\label{fig:n}}
\end{figure}

OBJECT is a computer-generated 3D object image dataset using Blender~\cite{blender} as the rendering engine. Each image contains a 3D main object which consists of multiple basic object parts: ball, cylinder, cube, etc. Each main object is rendered using 4 independent generating attributes: object size, background color, rotation angle, and sub-object material. The~image size is 512 $\times$ 512. The~first version of the dataset contains 13 different main objects, and each one has more than 400 images. The~domain of attributes and resolution depends on the needed dataset size. Figure~\ref{fig:n} shows an example that also illustrates the workflow of new object image generation: Users can select the basic objects to form the main object, and~we output the corresponding three-view drawing helping people to make sure the main object configuration and parameters are correct. After~the user confirms the main object configuration, we can automatically synthesize over 400 images for the user-defined main object with different rendering attributes mentioned above. The~output datasets will contain all possible combinations of the attributes.
Our primary motivation for creating the OBJECT dataset is that it allows fast testing and idea iteration on zero-shot learning and 3D object~recognition.

\unskip

\section[\appendixname~\thesection]{Ablation on the Vehicle Classes}
\label{sec:abl}

Table~\ref{tab:abl} compares four settings for the vehicle experiment in Section~\ref{sec:res-imagenet}. In~the random-concept control, we randomly select four of the 25 candidate concepts per class. The~node-only setting uses the selected concepts with all edges removed. All three refined settings use the same GRN training and partial knowledge distillation~procedure.

\begin{table}[H]
\caption{Accuracy (\%) on the ImageNet validation set for the vehicle ablation (Section~\ref{sec:res-imagenet}).
\label{tab:abl}}
\begin{tabularx}{\textwidth}{lCC}
\toprule
\textbf{Setting} & \textbf{23 Vehicle Classes} & \textbf{All 1000 Classes} \\
\midrule
Original network                    & 68.78 & 69.77 \\
Random concepts                     & 62.35 & 67.83 \\
Nodes only                          & 71.57 & 69.80 \\
Nodes and edges, expert modification & 72.28 & 69.93 \\
\bottomrule
\end{tabularx}
\end{table}

Random concept selection lowers vehicle accuracy by 6.43 percentage points relative to the original network. With~selected nodes but no edges, vehicle accuracy is 2.79 points above that of the original network; including expert-modified edges adds a further 0.71~points.

\section[\appendixname~\thesection]{Sensitivity to the Parameters of Partial Knowledge Distillation}
\label{sec:sens}
Table~\ref{tab:sens} shows how the parameters of partial knowledge distillation influence the experiment on CUB-200-2011 (Section~\ref{sec:2.3}). One parameter was varied at a time while the others kept the values of Section~\ref{sec:append_dis}, and~each setting was run three times, with~the random seeds 0, 1, and~2. The~temperature of the GRN teacher, $T_{T1}$, has the largest influence: The accuracy on the unseen species rises from 8.5\% at $T_{T1}=1.5$ to 41.7\% at $T_{T1}=4$ and changes little beyond that. The~network is trained on images of the seen species only, so it learns the unseen species from the probability that the GRN assigns to them on these images, and~a low temperature leaves almost none of it (less than 0.3\% of the probability at $T_{T1}=1.5$, against~about 6\% at $T_{T1}=4$). A~higher temperature of the student, $T_S=3$, lowers the accuracy on the unseen species by three points, and~the temperature of the original-network teacher, $T_{T2}$, changes it by less than one point. This experiment uses the soft-label term only, so its weight $\alpha$ scales the whole loss: It changes the accuracy on the unseen species by about two points, but~a larger weight further lowers the accuracy on the seen species. This accuracy is unchanged at $\alpha=1$ and 3.2 points lower at $\alpha=5$.

\begin{table}[H]
\caption{Sensitivity of the experiment on CUB-200-2011 to the parameters of partial knowledge distillation: accuracy on the 50 unseen species (\%) and change in the accuracy on the 150 seen species (percentage points), as~the mean $\pm$ standard deviation over three runs. One parameter is varied at a time; an asterisk marks the value used in Section~\ref{sec:2.3}.
\label{tab:sens}}
\begin{tabularx}{\textwidth}{llcc}
\toprule
\textbf{Parameter} & \textbf{Value} & \textbf{Unseen Species} & \textbf{Change on Seen Species} \\
\midrule
$T_{T1}$ (GRN teacher) & 1.5 & 8.5 $\pm$ 2.5 & $-$1.8 $\pm$ 0.5 \\
 & 2 & 23.8 $\pm$ 2.1 & $-$1.9 $\pm$ 0.6 \\
 & 4 * & 41.7 $\pm$ 1.6 & $-$1.6 $\pm$ 0.0 \\
 & 8 & 42.1 $\pm$ 1.4 & $-$0.4 $\pm$ 0.6 \\
\midrule
$T_{S}$ (student) & 1 & 41.8 $\pm$ 1.1 & $-$2.0 $\pm$ 0.2 \\
 & 1.5 * & 41.7 $\pm$ 1.6 & $-$1.6 $\pm$ 0.0 \\
 & 3 & 38.7 $\pm$ 1.9 & $-$0.8 $\pm$ 0.4 \\
\midrule
$T_{T2}$ (original-network teacher) & 1 * & 41.7 $\pm$ 1.6 & $-$1.6 $\pm$ 0.0 \\
 & 2 & 41.7 $\pm$ 0.9 & $+$0.6 $\pm$ 0.3 \\
 & 4 & 40.8 $\pm$ 1.3 & $-$0.3 $\pm$ 0.3 \\
\midrule
$\alpha$ (weight of the soft-label term) & 1 & 39.6 $\pm$ 1.5 & 0.0 $\pm$ 0.2 \\
 & 2.5 * & 41.7 $\pm$ 1.6 & $-$1.6 $\pm$ 0.0 \\
 & 5 & 41.2 $\pm$ 0.8 & $-$3.2 $\pm$ 0.5 \\
\bottomrule
\end{tabularx}
\end{table}

\begin{adjustwidth}{-\extralength}{0cm}

\reftitle{References}

\PublishersNote{}
\end{adjustwidth}
\end{document}